\documentclass[preprint,12pt]{elsarticle}
\usepackage{amsmath,amssymb,amsfonts}
\usepackage{mathtools}
\usepackage{bm}
\usepackage{graphicx}
\usepackage{textcomp}
\usepackage{xcolor}
\usepackage{subcaption}
\usepackage{multirow}
\usepackage{url}
\usepackage{natbib}
\usepackage{booktabs}
\usepackage{hyperref}
\usepackage{algorithm}
\usepackage{algpseudocode}
\usepackage{appendix}

\usepackage{diagbox}
\usepackage{soul}
\journal{Neurocomputing}
\begin{document}
\begin{frontmatter}
\title{Beyond the Decision Boundary: Explaining Anomaly Detectors through Counterfactuals}
\author[a]{Long Tuan Vo}
\ead{volongtuan@hcmute.edu.vn}

\author[a]{Minh Tri Doan}
\ead{doanminhtri@hcmute.edu.vn}

\author[a]{Xuan Khoa Hoang Thai}
\ead{khoahtx@hcmute.edu.vn}

\author[b]{Thu Nguyen\corref{cor}}
\ead{nt.thu93@hutech.edu.vn}

\cortext[cor]{Corresponding author}

\affiliation[a]{
    organization={Faculty of Information Technology, Ho Chi Minh City University of Technology and Engineering},
    city={Ho Chi Minh City},
    country={Vietnam}
}

\affiliation[b]{
    organization={Faculty of Information Technology, HUTECH University},
    city={Ho Chi Minh City},
    country={Vietnam}
}

\cortext[cor]{Corresponding author}
\fntext[fn1]{Faculty of Information Technology, Ho Chi Minh City University of Technology and Engineering, Ho Chi Minh City, Vietnam}
\fntext[fn2]{Faculty of Information Technology, HUTECH University, Ho Chi Minh City, Vietnam}

\begin{abstract}
Counterfactual explanations for anomaly detection aim to identify changes that make an anomalous instance acceptable to a detector. However, crossing the decision boundary does not necessarily produce a counterfactual consistent with normal data. To this end, we propose Normal-Anchored Chart Reconstruction for Explanations (NACRE), a model-agnostic framework that incorporates local normal-data geometry into counterfactual generation. NACRE constructs overlapping, bounded local charts from normal observations and reconstructs search proposals through these charts before evaluating their validity and quality. Experiments on 20 datasets with three anomaly detectors and eight baselines show that NACRE achieves full validity on all evaluated datasets and the best overall scores for Density, Distance, RMS, and Normality. The ablation results indicate that chart-based candidate generation and neighborhood locality account for the main gains. The held-out results suggest that NACRE generates counterfactuals that better reflect the local structure of unseen normal observations.
\end{abstract}
\end{frontmatter}

\section{Introduction}\label{sec:intro}
Anomaly detection aims to identify observations that deviate considerably from normal patterns and has become an important component of modern intelligent systems~\cite{li2023survey}, particularly in cybersecurity, industrial monitoring, healthcare, finance, and Internet-of-Things environments~\cite{chatterjee2022iot,ruff2021unifying}. The performance of detectors has improved thanks to advances in machine learning; however, many anomaly detectors operate as black-box models whose decisions are difficult to interpret~\cite{yepmo2022anomaly}. To make these detectors transparent, explainable artificial intelligence methods can be adopted~\cite{vo2026explainability,vu2026contrastive}. While feature attribution techniques, such as SHAP~\cite{lundberg2017unified} and LIME~\cite{ribeiro2016should}, can identify influential variables by estimating individual feature contributions, counterfactual explanation (CE) methods offer complementary insights by generating modified instances that change the prediction~\cite{verma2024counterfactual}. In anomaly detection, CEs address a practical question: What changes are required for an anomalous sample to be considered normal? Answering this question provides not only the variables that should be modified but also the direction and magnitude of the required changes, thereby supporting decision-making and corrective actions in applications such as industrial fault diagnosis and system monitoring~\cite{cummins2024explainable}.

\begin{figure}[!ht] 
    \centering
    \begin{subfigure}[b]{0.48\linewidth}
        \centering
        \includegraphics[width=\linewidth]{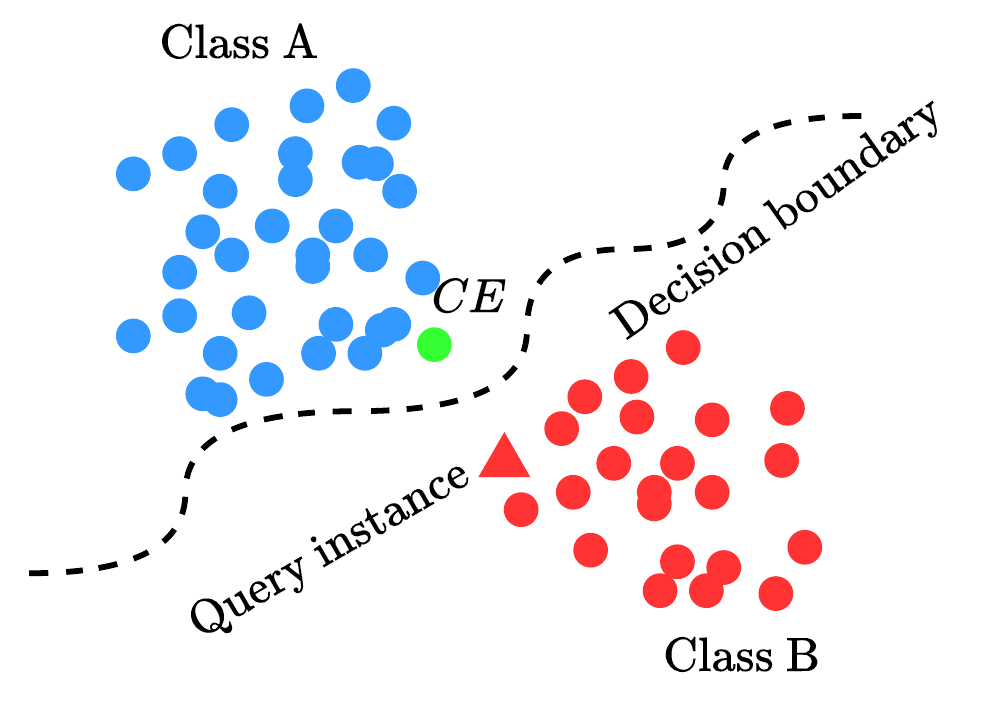}
        \caption{Classification}
        \label{fig:classification}
    \end{subfigure}
    \hfill
    \begin{subfigure}[b]{0.48\linewidth}
        \centering
        \includegraphics[width=\linewidth]{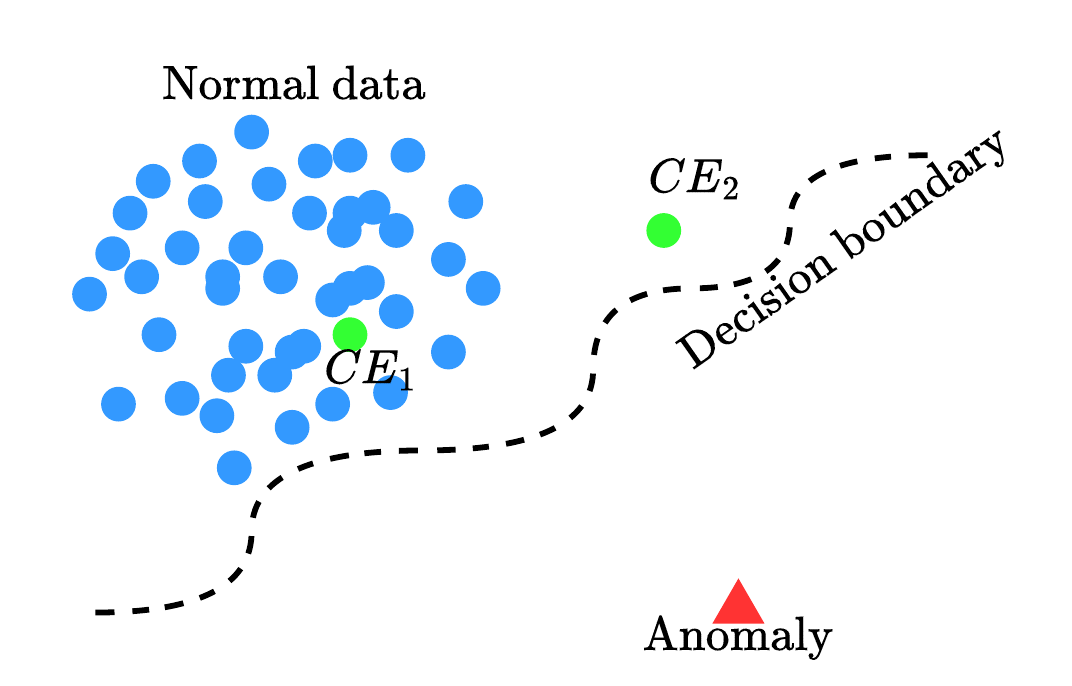}
        \caption{Anomaly detection}
        \label{fig:anomaly}
    \end{subfigure}
    \caption{Comparison of CEs in classification and anomaly detection. (a) A counterfactual changes the predicted class by crossing the decision boundary. (b) Both $CE_1$ and $CE_2$ are accepted by the anomaly detector, but only $CE_1$ lies in a region well supported by normal observations.}
    \label{fig:comparison}
\end{figure}

Traditional CE methods commonly focus on prediction validity and proximity to the original instance~\cite{wachter2017counterfactual,mothilal2020explaining}, yet this does not guarantee that the resulting counterfactual is supported by the normal data distribution~\cite{laugel2019dangers,kanamori2020dace,zhou2025eace}. In other words, crossing the decision boundary alone is insufficient to ensure a plausible explanation, as shown in Fig.~\ref{fig:comparison}. For example, consider a hypothetical fraudulent transaction $(\$2,000;30)$, meaning a \$2,000 purchase occurring 30 times within a day, whereas legitimate transactions are typically below \$1,000 and occur only a few times per day. A counterfactual of $(\$800;30)$ may suffice to alter the detector's prediction, yet it remains far from typical legitimate transactions due to its daily frequency of 30.

To address this limitation, several methods incorporate information from the underlying data distribution~\cite{kanamori2020dace,poyiadzi2020face,van2021interpretable,pawelczyk2020learning}. More specifically for anomaly detection,~\citet{zhou2025eace} introduce density and normal-region boundary constraints to encourage counterfactuals toward normal data.  Although these methods incorporate distributional information through different mechanisms, they do not explicitly reconstruct search proposals using bounded local geometric representations of normal observations.

\begin{figure*}[!ht]
    \centering
    \includegraphics[width=\linewidth]{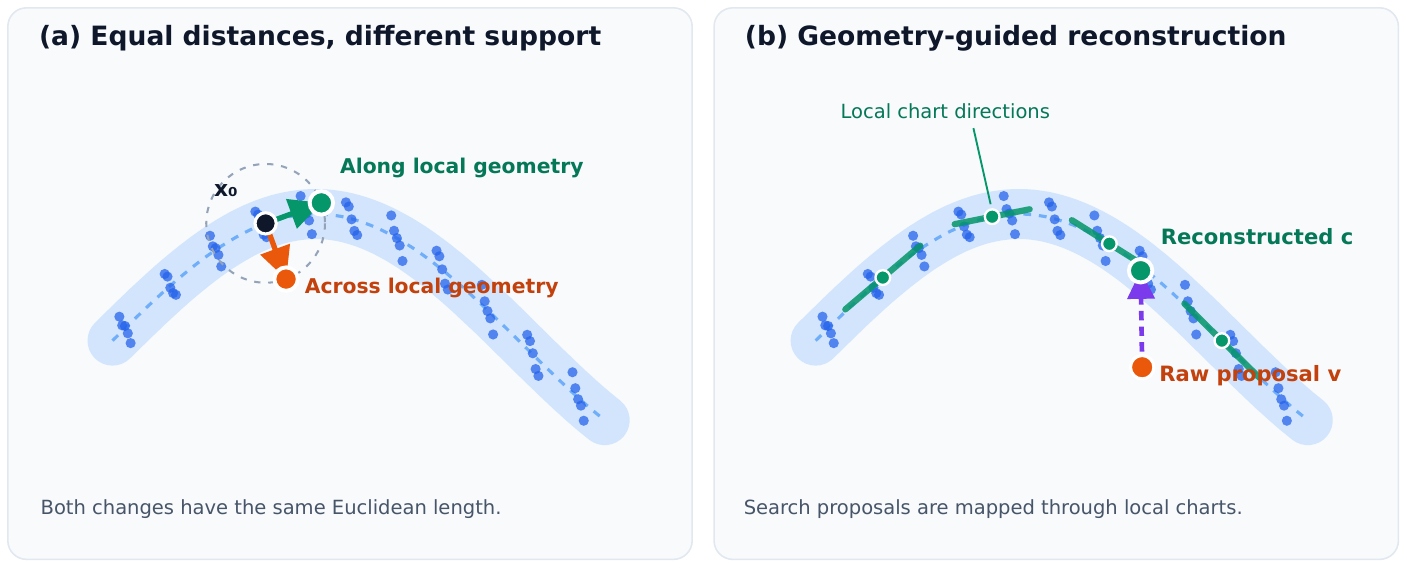}
    \caption{Motivation for geometry-guided counterfactual generation. (a) Two perturbations of equal Euclidean distance may exhibit different levels of normal-data support: moving along the local data geometry preserves observed feature relationships, whereas moving across it may lead to poorly supported regions. (b) NACRE leverages local geometric representations of normal observations to reconstruct raw search proposals before evaluating the resulting counterfactual candidates.}
    \label{fig:motivation}
\end{figure*}
In practice, normal data may exhibit complex dependencies among features, with distinct local characteristics across regions~\cite{roweis2000nonlinear,zhang2004principal}. For instance, when normal observations form a narrow curved region, moving along its local structure can preserve feature relationships, whereas moving across it may produce combinations with poor support, as illustrated in Fig.~\ref{fig:motivation}(a). This suggests that local geometry can guide the generation of CEs~\cite{tsiourvas2024manifold}. Motivated by this observation, we propose Normal-Anchored Chart Reconstruction for Explanations, called NACRE, a counterfactual generation framework that incorporates local normal-data geometry into the search process. Specifically, it constructs overlapping local charts from normal observations and evaluates search proposals only after reconstructing them through these charts, as illustrated in Fig.~\ref{fig:motivation}(b). By integrating local reconstruction into candidate generation, NACRE aims to produce counterfactuals that are both accepted by the detector and consistent with local regions.

The main contributions of this work are summarized as follows:
\begin{itemize}
    \item Introducing a normal-anchored local-chart representation that captures feature relationships locally through overlapping, bounded reconstructions. 

    \item Developing NACRE, a model-agnostic counterfactual generation framework that reconstructs search proposals through local normal-data charts before evaluating them.

    \item Conducting extensive experiments on 20 datasets with three anomaly detectors, showing that NACRE generally outperforms eight baselines across multiple criteria.
\end{itemize}

\section{Related work}\label{sec:related}
\subsection{Counterfactual explanations and data support}
CEs have been extensively studied to explain machine learning predictions by identifying alternative instances that produce a desired outcome~\cite{verma2024counterfactual,guidotti2024counterfactual}. Early approaches primarily focused on prediction validity and proximity to the original instance. Wachter et al.~\cite{wachter2017counterfactual} introduced an optimization-based formulation that generates a counterfactual by minimizing prediction and proximity losses. Building upon this formulation, Diverse Counterfactual Explanations (DiCE)~\cite{mothilal2020explaining} incorporates diversity to generate multiple alternative explanations. Similarly, Multi-Objective Counterfactuals (MOC)~\cite{dandl2020multi} formulates counterfactual generation as a multi-objective optimization problem involving validity, proximity, sparsity, and closeness to observed data. Although these approaches address important properties of CEs, optimizing prediction changes and feature distances alone cannot ensure that generated instances are well supported by the underlying data distribution~\cite{laugel2019dangers,kanamori2020dace}.

To improve data support, several methods use observed instances in the generation process~\cite{redelmeier2024mcce}. Nearest Instance Counterfactual Explanations (NICE) \cite{brughmans2024nice} starts from the nearest instance with a different prediction and iteratively replaces feature values to construct counterfactuals, with variants targeting sparsity, proximity, and plausibility. Feasible and Actionable Counterfactual Explanations (FACE)~\cite{poyiadzi2020face} constructs a graph over observed data and identifies counterfactual paths using graph-based search. By using neighboring observations and connected regions of the data, these methods provide alternatives to unconstrained feature-space optimization. Nevertheless, using observed instances as references is different from modeling the local feature dependencies that characterize normal data.

\subsection{Counterfactual explanations for anomaly detection}

CEs have also attracted increasing attention in explaining anomaly detection decisions~\cite{haldar2021reliable,cummins2024explainable,li2023survey}. Several studies have focused on time-series anomalies, where generating valid explanations requires preserving temporal relationships. For example, Sulem et al.~\cite{sulem2022diverse} proposed Counterfactual Ensemble Explanations, a model-agnostic framework that generates multiple counterfactual time series while considering validity, proximity, plausibility, and diversity. More recently, Jeong et al.~\cite{jeong2026joce} introduced JoCE, which jointly identifies relevant temporal regions and generates CEs while accounting for temporal continuity and minimality. Although these methods are effective for sequential data, their temporal modeling mechanisms target structural dependencies that differ from those of general tabular data.

For tabular anomaly detection, EACE~\cite{zhou2025eace} explicitly incorporates distributional information into counterfactual optimization. It combines validity, proximity, density, and normal-region boundary losses within a genetic algorithm to encourage generated instances toward regions associated with normal observations. In particular, its density objective favors regions with stronger normal-data support, while its boundary formulation characterizes the extent of normal regions. Density-Based Counterfactuals for Outliers (DCFO)~\cite{amico2026dcfo} generates counterfactuals for Local Outlier Factor (LOF) by partitioning the feature space into regions where the LOF score varies smoothly, enabling gradient-based search. More recently, Guan et al.~\cite{guan2026generating} proposed GLEAN, which employs generative adversarial networks to produce plausible counterfactuals for anomaly interpretation. It combines prototype-guided perturbations with a density-aware discriminator to encourage generated instances toward the normal-data distribution. Zhou et al.~\cite{zhou2026detection} introduced EAD-CE, whose sparse counterfactual generation (SCG) step uses the nearest normal observation to guide changes to a subset of features. The framework then uses the resulting perturbations to estimate feature importance and iteratively refine the anomaly detector. In contrast, NACRE constructs bounded local geometric representations from normal observations and uses them to reconstruct search proposals before evaluating candidate counterfactuals. This allows local feature relationships to shape the candidate generation process directly.

\subsection{Geometry-aware representations for counterfactual generation}

Beyond objective-function design, the representation used to generate counterfactual candidates directly affects their plausibility~\cite{pawelczyk2020learning,redelmeier2024mcce}. C-CHVAE \cite{pawelczyk2020learning} employs a learned generative representation and searches within a latent space for alternatives that change the model prediction. Similarly, CP-ILS~\cite{piaggesi2024counterfactual} learns a linear latent representation informed by input features and model predictions to generate counterfactual and prototypical explanations. These approaches demonstrate how alternative search representations can support counterfactual generation beyond direct optimization in the original feature space.

Another relevant research direction concerns manifold learning, which seeks to characterize the lower-dimensional geometric structure underlying high-dimensional observations. Classical methods such as Isomap, Locally Linear Embedding, and Local Tangent Space Alignment exploit neighborhood relationships to approximate this structure~\cite{tenenbaum2000global,roweis2000nonlinear,zhang2004principal}. In particular, local tangent-space representations capture dominant directions of variation within neighboring observations, providing geometric information that cannot be fully characterized by pairwise distances alone. Local polynomial approximation further allows nonlinear deviations from a tangent plane to be represented~\cite{sober2020mmls}. In the context of explainability,~\citet{sohns2023decision} explored linear projections, including local principal component analysis, for interactive visualization and counterfactual reasoning.~\citet{tsiourvas2024manifold} investigated manifold-aligned counterfactual generation using LOF-based constraints and optimization techniques that exploit neural-network structure. Together, these studies suggest that local geometric structure can guide counterfactuals toward the observed data manifold.

Building on these insights, NACRE employs overlapping, bounded local reconstructions learned exclusively from normal observations. Unlike approaches relying on a single learned latent decoder or incorporating geometric information only through optimization penalties, NACRE reconstructs candidate solutions through local normal-data representations before evaluating their validity and quality. This design combines local geometric approximation with counterfactual optimization, allowing candidate generation to account for feature relationships observed within normal neighborhoods.

\section{NACRE: Normal-Anchored Chart Reconstruction for Explanations}
\label{sec:method}

\subsection{Problem formulation}
\label{sec:problem}

Let $\mathcal{X}_N=\{x_1,\ldots,x_n\}\subset\mathbb{R}^d$ be a set of normal observations, and let $f:\mathbb{R}^d\rightarrow\mathbb{R}$ denote a trained anomaly detector, where $f(x)\geq0$ indicates a normal prediction. Given an anomalous observation $x_a$ with $f(x_a)<0$, the objective is to generate CEs that are accepted by the detector while being consistent with normal data.

A central challenge is that the detector may accept instances that are not well supported by the normal data distribution~\cite{poyiadzi2020face}. Therefore, finding a plausible CE requires more than crossing the decision boundary. Where normal observations are located, and how their features vary together, must also be accounted for. NACRE addresses this issue by learning local geometric representations from normal observations. Instead of evaluating search proposals directly, it reconstructs them through these representations before computing their objective values. 

All computations are performed in standardized feature space, using a transformation fitted exclusively on normal training data. For simplicity, the notation $x$ denotes a standardized observation throughout this section.

\subsection{Local geometric representation of normal data}
\label{sec:charts}

Normal data often exhibit distinct local structures across the feature space. For example, points in one region may vary mainly along one direction, while points in another region follow a different direction. Local principal component analysis provides a simple way to capture such variations from neighboring observations~\cite{zhang2004principal}. Following this idea, NACRE constructs a local representation, referred to as a \emph{chart}, around each normal observation. For each anchor $x_i$, let $\mathcal{N}_k(x_i)$ denote its $k$ nearest normal neighbors. The neighborhood mean $\mu_i$, the leading principal directions $U_i\in\mathbb{R}^{d\times r_i}$, and the diagonal matrix of corresponding standard deviations $D_i$ are computed, where $r_i$ denotes the local dimension.

For each neighboring point $x_j$ in $\mathcal{N}_k(x_i)$, its local coordinates and reconstruction residual are given by:
\begin{equation}
\begin{aligned}
    t_{ij} &= D_i^{-1}U_i^\top(x_j-\mu_i),\\
    y_{ij} &= (I-U_iU_i^\top)(x_j-\mu_i).
\end{aligned}
\label{eq:local_coordinates}
\end{equation}

The coordinates $t_{ij}$ describe the position of $x_j$ along the local principal directions, while $y_{ij}$ captures the residual component orthogonal to these directions. These quantities define a local reconstruction map:
\begin{equation}
    g_i(t)=\mu_i+U_iD_it+h_i(t),
    \qquad t\in\mathcal{B}_i,
    \label{eq:chart}
\end{equation}
where $h_i(t)$ models the reconstruction residual and $\mathcal{B}_i$ defines the region covered by the chart. The simplest choice is $h_i(t)=0$, which gives a linear reconstruction. To represent curved local patterns, a quadratic correction is also considered, with its coefficients fitted to the residuals using regularized regression. This follows the idea of using local polynomial models to approximate nonlinear geometry~\cite{sober2020mmls}. NACRE retains the quadratic correction only when it provides sufficient improvement relative to its additional complexity; otherwise, the chart remains linear.

Because each chart is learned from a limited neighborhood, its coordinates are restricted to
\begin{equation}
    \mathcal{B}_i=
    \left\{t\in\mathbb{R}^{r_i}:\|t\|_2^2\leq T_i\right\},
    \label{eq:chart_domain}
\end{equation}
where $T_i$ is an empirical quantile of the squared coordinate norms of neighboring observations. This prevents reconstruction from extending indefinitely beyond the region used to fit the chart.

Collectively, the charts define the normal-data geometric representation:
\begin{equation}
    \widehat{\mathcal{M}}_N
    =\bigcup_{i=1}^{n}g_i(\mathcal{B}_i).
    \label{eq:normal_support}
\end{equation}

This representation aggregates local patterns learned across different regions of the normal data, providing an empirical, sample-based approximation of the normal-data support. Further details on local model selection are provided in~\ref{app:implementation}.

\subsection{Chart-based counterfactual generation}
\label{sec:decode}

Once the local charts have been constructed, NACRE uses them to generate counterfactual candidates. The key step is to reconstruct each search proposal through a nearby chart before evaluating it. Mathematically, let $v\in\mathbb{R}^d$ be a proposal generated by the search algorithm. Given chart $i$, $v$ is first mapped to the chart's local coordinates:
\begin{equation}
    t_i(v)=D_i^{-1}U_i^\top(v-\mu_i).
    \label{eq:proposal_coordinates}
\end{equation}

Because these coordinates may fall outside the chart domain, they are projected onto $\mathcal{B}_i$ to reconstruct the proposal as:
\begin{equation}
    R_i(v)=g_i\left(\Pi_{\mathcal{B}_i}(t_i(v))\right),
    \label{eq:local_decoder}
\end{equation}
where $\Pi_{\mathcal{B}_i}$ denotes the Euclidean projection onto the bounded coordinate region. A proposal may be close to several charts. Instead of assigning it to a fixed chart, NACRE considers its $m$ nearest normal anchors, denoted by $\mathcal{A}_m(v)$, and selects the reconstruction closest to the original proposal:
\begin{equation}
\begin{aligned}
    i^*(v)&=\arg\min_{i\in\mathcal{A}_m(v)}
    \|v-R_i(v)\|_2^2,\\
    R(v)&=R_{i^*(v)}(v).
\end{aligned}
\label{eq:decoder}
\end{equation}

The final candidate is $c=R(v)$, which belongs to one of the learned chart regions. Thus, rather than evaluating an arbitrary proposal $v$, NACRE evaluates its reconstructed version $c$. This is the main difference between NACRE and approaches that use geometric information only as an additional penalty. In NACRE, local geometry directly determines the candidates evaluated during the search. Nevertheless, reconstruction does not guarantee that a candidate will be accepted by the detector or be well supported by normal observations. These properties are considered in the optimization objective.

\subsection{Counterfactual optimization}
\label{sec:loss}

NACRE evaluates each reconstructed candidate according to four criteria: validity, proximity, relative density, and neighborhood consistency.

First, a valid CE must be classified as normal by the detector. The validity loss is therefore defined as:
\begin{equation}
    L_{\mathrm{val}}(c)=\max(0,-f(c)).
    \label{eq:validity_loss}
\end{equation}

Second, the change from the anomalous query is measured using the squared Euclidean distance in standardized coordinates:
\begin{equation}
    L_{\mathrm{prox}}(c,x_a)
    =\frac{\|c-x_a\|_2^2}{d}.
    \label{eq:proximity_loss}
\end{equation}

Third, candidates are encouraged to lie in regions with stronger normal-data support. For this purpose, a separate LOF model~\cite{breunig2000lof} is trained on normal observations. Let $q_{\mathrm{LOF}}(c)$ denote its score, with larger values indicating greater normality. The corresponding loss is
\begin{equation}
    L_{\mathrm{dens}}(c)=-q_{\mathrm{LOF}}(c).
    \label{eq:density_loss}
\end{equation}
This score measures relative local density rather than probability density. The LOF model used here is independent of the detector being explained.

Finally, the distance from a candidate to nearby normal observations is measured as:
\begin{equation}
    L_{\mathrm{knn}}(c)=
    \frac{1}{kd}\sum_{x_j\in\mathcal{N}_k(c)}
    \|c-x_j\|_2^2,
    \label{eq:knn_loss}
\end{equation}
where $\mathcal{N}_k(c)$ contains the $k$ nearest normal observations. This term favors candidates that remain close to observed normal samples, complementing the local geometric reconstruction.

The four losses are combined as
\begin{equation}
\begin{aligned}
    J(c;x_a)={}&
    \lambda_{\mathrm{val}}\frac{L_{\mathrm{val}}(c)}{s_{\mathrm{val}}}
    +\lambda_{\mathrm{prox}}\frac{L_{\mathrm{prox}}(c,x_a)}{s_{\mathrm{prox}}}
    +\lambda_{\mathrm{dens}}\frac{L_{\mathrm{dens}}(c)}{s_{\mathrm{dens}}}
    +\lambda_{\mathrm{knn}}\frac{L_{\mathrm{knn}}(c)}{s_{\mathrm{knn}}},
\end{aligned}
\label{eq:objective}
\end{equation}
where $\lambda$ controls the contribution of each loss and $s$ denotes its normalization factor, estimated from normal training data.

Since all candidates are reconstructed before evaluation, the search minimizes $J(R(v);x_a)$ rather than $J(v;x_a)$. The reconstruction step guides candidate generation, while the objective determines which reconstructed candidates are preferred.

\subsection{Search and counterfactual selection}
\label{sec:search}

NACRE uses a genetic algorithm to optimize the proposals~\cite{zames1981genetic}. This choice allows the method to work with black-box detectors and a reconstruction operator that may not be differentiable.

For each anomalous query, the algorithm starts with a population containing the query, perturbed observations, and sampled normal points. At every generation, proposals are reconstructed through the local charts and evaluated using Eq.~\eqref{eq:objective}. Selection, crossover, and mutation are then applied to produce the next population. All reconstructed candidates accepted by the detector are stored in an archive. After the search, duplicate candidates are removed, and the remaining explanations are ranked by their objective values. NACRE returns up to $K$ distinct valid CEs, where $K$ is the requested number of explanations. If fewer than $K$ valid candidates are found, no invalid solutions are added to complete the output.

Algorithm~\ref{alg:nacre} summarizes the procedure. 
The search budget, objective weights, and other implementation settings are reported in~\ref{app:implementation}.

\begin{algorithm}[htbp]
\caption{NACRE counterfactual generation}
\label{alg:nacre}
\begin{algorithmic}[1]
\Require Detector $f$, normal charts, query $x_a$, number of CEs $K$
\Ensure Counterfactual set $\mathcal{C}_{\mathrm{cf}}$
\State Initialize population $\mathcal{P}$ and archive $\mathcal{C}\gets\emptyset$
\While{search budget is not exhausted}
    \For{each proposal $v\in\mathcal{P}$}
        \State Reconstruct $c\gets R(v)$ using Eq.~\eqref{eq:decoder}
        \State Evaluate $J(c;x_a)$ using Eq.~\eqref{eq:objective}
        \If{$f(c)\geq0$}
            \State Add $c$ to $\mathcal{C}$ if distinct
        \EndIf
    \EndFor
    \State Update $\mathcal{P}$ through genetic operations
\EndWhile
\State Rank candidates in $\mathcal{C}$ by their objective values
\State \Return Top $\min(K,|\mathcal{C}|)$ candidates
\end{algorithmic}
\end{algorithm}

\section{Experiments}\label{sec:experiment}
This section presents the experimental setup in Sec.~\ref{sec:setup}, including the datasets, detectors, and baseline methods, followed by the experimental protocol and metrics in Sec.~\ref{sec:protocol}.

\subsection{Experimental setup}\label{sec:setup}
\begin{table}[t]
\centering
\caption{Characteristics of the 20 datasets used in the experiments. The minority class defines anomalies in the first group. ADBench datasets use binary labels, with label 1 denoting anomalies. Anomaly counts ($n_a$) appear in parentheses. Normal observations are split into fitting (Fit, 80\%) and held-out evaluation (Eval, 20\%) subsets.}
\label{tab:datasets}
\resizebox{\textwidth}{!}{%
\begin{tabular}{@{}clrrrcrr@{}}
\toprule
 & Dataset & Samples & Features & Classes & Anomaly class ($n_a$) & Fit & Eval \\
\midrule
\multirow{10}{*}{\rotatebox[origin=c]{90}{\scriptsize\bfseries Minority-Class Datasets}} & BreastCancer & 569 & 30 & 2 & M (212) & 285 & 72 \\
 & Dermatology & 358 & 34 & 6 & 6 (20) & 270 & 68 \\
 & Glass & 214 & 9 & 6 & 6 (9) & 164 & 41 \\
 & Ionosphere & 351 & 34 & 2 & b (126) & 180 & 45 \\
 & Optdigits & 5620 & 64 & 10 & 0 (554) & 4052 & 1014 \\
 & Shuttle & 58000 & 9 & 7 & 6 (10) & 46392 & 11598 \\
 & Sonar & 208 & 60 & 2 & R (97) & 88 & 23 \\
 & StatlogHeart & 270 & 13 & 2 & 2 (120) & 120 & 30 \\
 & Vertebral & 310 & 6 & 3 & Hernia (60) & 200 & 50 \\
 & Yeast & 1484 & 8 & 10 & ERL (5) & 1183 & 296 \\
\midrule
\multirow{10}{*}{\rotatebox[origin=c]{90}{\scriptsize\bfseries Labeled AD Benchmarks}} & Pima & 768 & 8 & 2 & 1 (268) & 400 & 100 \\
 & Vowels & 1456 & 12 & 2 & 1 (50) & 1124 & 282 \\
 & SteelPF & 1941 & 27 & 2 & 1 (673) & 1014 & 254 \\
 & Cardio. & 2114 & 21 & 2 & 1 (466) & 1318 & 330 \\
 & Satimage-2 & 5803 & 36 & 2 & 1 (71) & 4585 & 1147 \\
 & Pendigits & 6870 & 16 & 2 & 1 (156) & 5371 & 1343 \\
 & Lymph. & 148 & 18 & 2 & 1 (6) & 113 & 29 \\
 & WBC & 223 & 9 & 2 & 1 (10) & 170 & 43 \\
 & Stamps & 340 & 9 & 2 & 1 (31) & 247 & 62 \\
 & Wilt & 4819 & 5 & 2 & 1 (257) & 3649 & 913 \\
\bottomrule
\end{tabular}%
}
\end{table}

\textbf{Datasets and Anomalies.} The reported benchmark comprises 20 publicly available tabular datasets, including ten from the UCI Machine Learning Repository~\cite{uci_repository} and ten from ADBench~\cite{han2022adbench}. For the UCI datasets, the minority class was treated as anomalous and all remaining classes as normal, following~\cite{zhou2025eace,sugiyama2013rapid,ijcai2016p257}. For the ADBench datasets, the original labels were used. In both groups, normal observations were split into fitting (80\%) and held-out evaluation (20\%) subsets. For each dataset and explained detector, up to ten labeled anomalies flagged by the detector were selected as queries, ranked from most to least anomalous. Tab.~\ref{tab:datasets} summarizes the datasets, and~\ref{app:queries} reports the query counts by detector.

\textbf{Anomaly detectors.} Three widely used unsupervised detectors were used, including novelty-mode LOF with 20 neighbors~\cite{breunig2000lof}, Isolation Forest (IForest) with 100 trees~\cite{liu2008isolation}, and RBF one-class SVM (OCSVM) with $\gamma=\texttt{scale}$~\cite{scholkopf2001estimating}. The LOF/IForest contamination settings and OCSVM $\nu$ are 0.05~\cite{zhou2025eace}. During counterfactual generation, the detector remained fixed and was treated as a black-box prediction model.

\textbf{Baselines.} The main comparison includes eight baselines representing several approaches to counterfactual generation: proximity-based optimization (Wachter), diverse generation (DiCE), methods guided by observed instances (NN-CE, FACE, and NICE), latent-space search (C-CHVAE), and methods designed for anomaly detection (EACE and SCG). NN-CE serves as a simple retrieval baseline. For each anomalous query, it returns the five nearest distinct normal training observations accepted by the explained detector, ranked by Euclidean distance. It provides a reference for assessing the benefit of generating new counterfactuals. Tab.~\ref{tab:baselines} summarizes the methods, while detailed implementation settings are provided in~\ref{app:baselines}.

\begin{table}[t]
    \centering
    \small
    \setlength{\tabcolsep}{4pt}
    \renewcommand{\arraystretch}{1.12}
    \caption{Baselines used in the main comparison.}
    \label{tab:baselines}
    \begin{tabular}{@{}p{0.22\linewidth} p{0.75\linewidth}@{}}
        \toprule
        Method & Description \\
        \midrule
        NN-CE
            & Retrieves the nearest normal training observations accepted
              by the explained detector. \\
        Wachter~\cite{wachter2017counterfactual}
            & Optimizes for the target prediction while penalizing
              distance from the query. \\
        DiCE~\cite{mothilal2020explaining}
            & Generates multiple counterfactuals with an objective that
              encourages diversity among them. \\
        FACE~\cite{poyiadzi2020face}
            & Searches a graph of observed instances for a path to an
              endpoint accepted by the detector. \\
        NICE~\cite{brughmans2024nice}
            & Iteratively copies feature values from the nearest accepted
              normal observation. The plausibility variant selects edits
              using the detector score and autoencoder reconstruction error. \\
        C-CHVAE~\cite{pawelczyk2020learning}
            & Searches the latent space of a variational autoencoder for
              counterfactuals. \\
        EACE~\cite{zhou2025eace}
            & Uses genetic search with validity, proximity, density,
              and normal-region boundary losses. \\
        SCG~\cite{zhou2026detection}
            & Uses the sparse counterfactual generation step of EAD-CE
              to move selected features toward the nearest accepted normal
              observation, with the explained detector held fixed. \\
        \bottomrule
    \end{tabular}
\end{table}

\subsection{Experimental protocol and metrics}\label{sec:protocol}
\begin{figure*}[t]
    \centering
    \includegraphics[width=\linewidth]{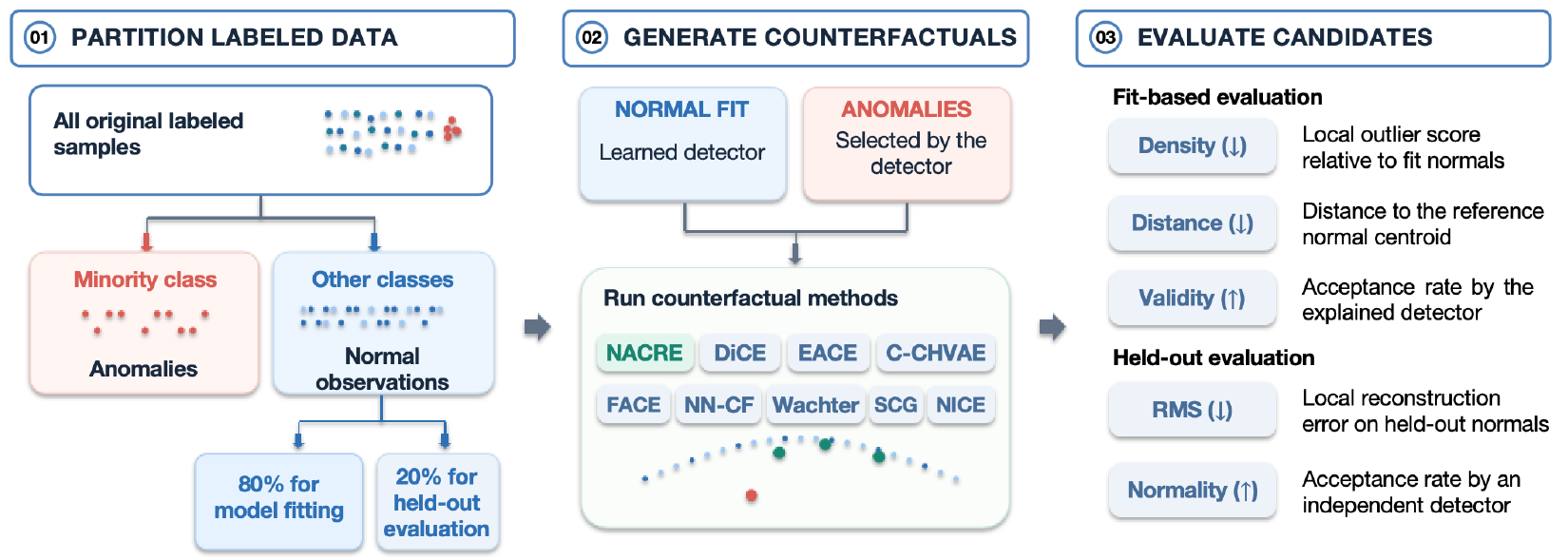}
        \caption{Overview of the experimental evaluation protocol. The partitioning step illustrates the UCI datasets, for which the minority class defines anomalies. For the ADBench datasets, normal and anomalous observations are identified using the provided binary labels. In both groups, normal observations are split into fitting (80\%) and held-out evaluation (20\%) subsets. Up to ten labeled anomalies flagged by each explained detector are selected as queries. Counterfactuals are evaluated using Density and Distance based on fitting normals, Validity based on the explained detector, and RMS and Normality based on held-out normal observations.}
    \label{fig:protocol}
\end{figure*}
The overview of the evaluation protocol is shown in Fig.~\ref{fig:protocol}. For each query (anomalous sample), five counterfactuals are requested, except for Wachter, NICE, and SCG, for which one is requested. All competing methods share the same data splits, explained detectors, and query instances. Metric values are computed within each query and run, averaged over runs with defined values for that query, and then summarized across anomaly--detector queries within each dataset. Five runs are performed for stochastic methods (DiCE, NICE, EACE, C-CHVAE, and NACRE), while deterministic methods (Wachter, FACE, NN-CE, and SCG) are run once. The quality of generated counterfactuals is assessed using the following metrics:

\begin{itemize}
    \item \textbf{Validity} measures the proportion of requested counterfactuals that are successfully generated and classified as normal by the explained detector~\cite{guidotti2024counterfactual}. For an anomalous query $x_a$, validity is defined as:
    \begin{equation}
    Validity(x_a)=\frac{1}{K}\sum_{x_{cf}\in\mathcal{C}(x_a)}
    \mathbb{I}\!\left(f(x_{cf})\geq0\right),
    \end{equation}
    where $\mathcal{C}(x_a)$ denotes the set of returned counterfactuals, $K$ is the requested number of counterfactuals, $f(\cdot)$ is the explained anomaly detector, and $\mathbb{I}(\cdot)$ is the indicator function. Missing outputs are counted as failures; duplicate outputs are counted only once. Higher values indicate better performance, with a value of 1 indicating that all requested counterfactuals are generated and accepted.

    \item \textbf{Density} evaluates whether a generated counterfactual resides in a dense normal data region~\cite{zhou2025eace}, defined as:
    \begin{equation}
    Density(x_{cf})=\frac{\sum_{o \in N_k(x_{cf})} lrd_k(o)}{|N_k(x_{cf})| \cdot lrd_k(x_{cf})},
    \end{equation}
    where $N_k(x_{cf})$ denotes the set of $k$ nearest neighbors of $x_{cf}$ and $lrd_k(\cdot)$ is the local reachability density. Lower values indicate greater local density relative to neighboring fit-normal observations. Following~\cite{zhou2025eace}, Density is computed as the LOF score with $k=10$ using the fit-normal reference set.
    
    \item \textbf{Distance} measures the proximity of a generated counterfactual to the normal source-class centroid closest to the query in standardized feature space~\cite{zhou2025eace}. Denoting this centroid by $c$, the metric is defined as:
    \begin{equation}
        Distance(x_{cf})=\|x_{cf}-c\|_2,
    \end{equation}
    where $\|\cdot\|_2$ denotes the Euclidean distance. Lower values indicate that the generated counterfactual lies closer to a plausible normal region. Notably, for the ADBench datasets, $c$ is the centroid of all fit-normal observations because the source labels distinguish only normal and anomalous instances. 
\end{itemize}

Importantly, when evaluating counterfactual quality in anomaly detection, normal-data support is prioritized. Unlike classification settings, anomalous queries may lie far from normal regions, making proximity to the original query alone an insufficient indicator of explanation quality~\cite{zhou2025eace}. Density and Distance are therefore used instead of proximity. Nevertheless, proximity remains part of the optimization objective to discourage unnecessary feature changes.

Inspired by~\cite{li2026counterfactual,vivier2024cf}, a held-out evaluation protocol is also adopted to assess counterfactual normality through local structural consistency and cross-detector agreement. The held-out data are excluded from fitting both the explained detector and the counterfactual generators. More specifically:

\begin{itemize}
    \item \textbf{RMS} measures the local reconstruction error of a counterfactual relative to the reserved 20\% normal evaluation data. Let $x_{cf}$ denote the counterfactual in standardized feature space. Using its 20 nearest evaluation normals, a local mean $\mu_{cf}$ and an orthonormal basis $U_{cf}$ containing the first three principal directions are estimated. RMS is defined as:
    \begin{equation}
    RMS(x_{cf}) =\frac{\left\|(I-U_{cf}U_{cf}^{\top})(x_{cf}-\mu_{cf})\right\|_2}{\sqrt{d}},
    \end{equation}
    where $d$ is the number of features. Lower values indicate closer agreement with the local structure of normal evaluation observations.
    \item \textbf{Normality} measures the proportion of valid counterfactuals that are also classified as normal by an independent evaluation detector $g$, trained on held-out normal observations. Specifically, IForest is used when explaining LOF or OCSVM, and OCSVM is used when explaining IForest. Let $\mathcal{C}_v(x_a)$ denote the set of returned counterfactuals accepted by the explained detector. For queries with at least one valid counterfactual, Normality is defined as
    \begin{equation}
    Normality(x_a)=\frac{1}{|\mathcal{C}_v(x_a)|}
    \sum_{x_{cf}\in\mathcal{C}_v(x_a)}
    \mathbb{I}\!\left(g(x_{cf})\geq0\right).
    \end{equation}
    Higher values indicate greater agreement between the explained detector and an independent detector regarding the normality of the generated counterfactuals. 
\end{itemize}

It is important to note that Density, Distance, RMS, and Normality are evaluated only on counterfactuals accepted by the explained detector, whereas Validity accounts for all requested outputs, including missing counterfactuals. If a query yields no valid counterfactual in a run, its validity is zero, and the other four metrics are undefined for that run. Overall scores are computed as the arithmetic mean of the 20 dataset-level scores, with equal weight assigned to each dataset.

\section{Results}\label{sec:results}

\begin{figure}[t]
    \centering
    \includegraphics[width=\linewidth]{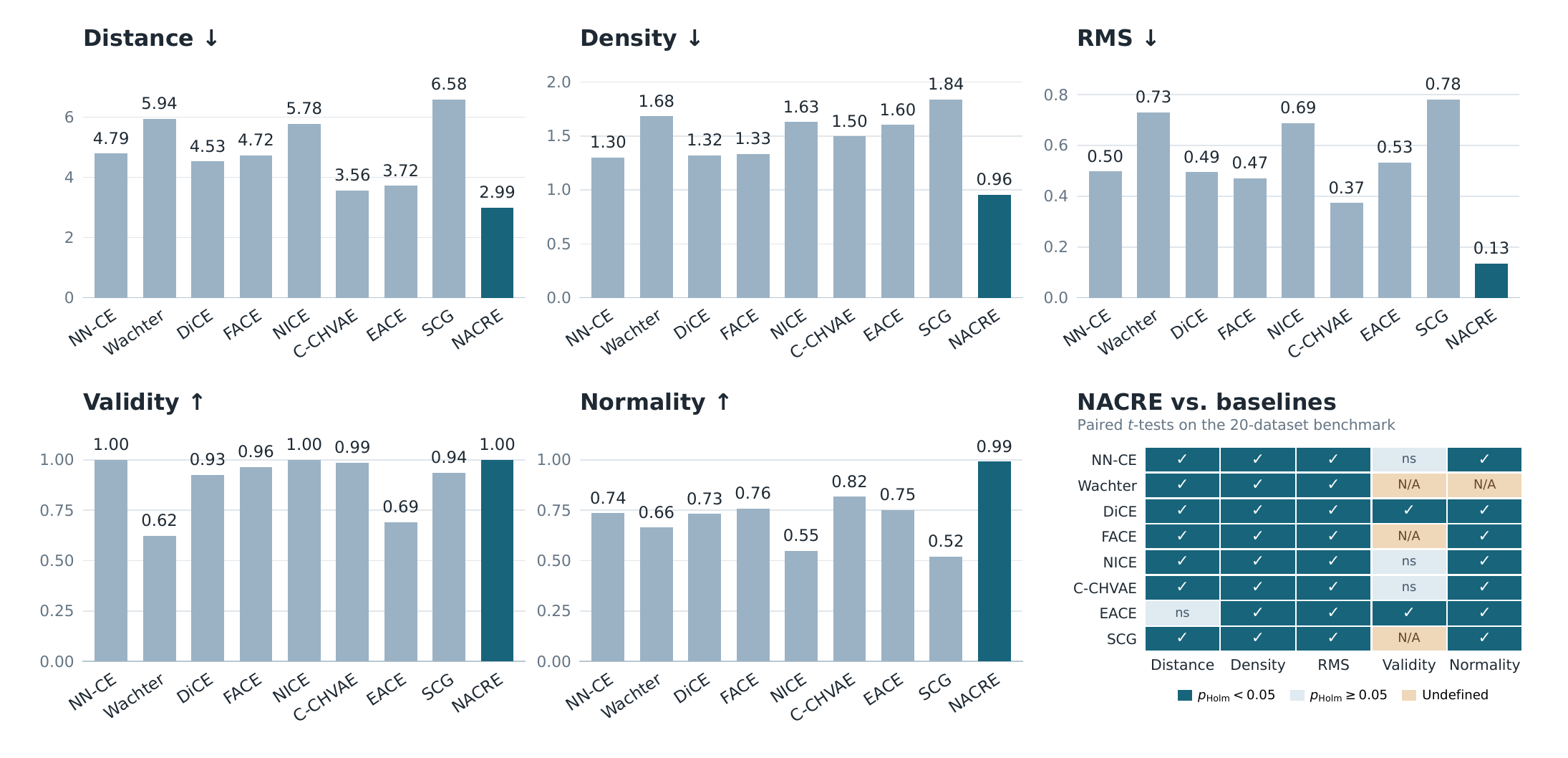}
    \caption{Overall performance of NACRE and eight baselines across 20 datasets and three anomaly detectors. Each bar is the equally weighted mean of the 20 dataset scores. The lower-right panel summarizes one-sided paired $t$-tests across five optimizer seeds on the common queries retained for each comparison.}
    \label{fig:overall-performance}
\end{figure}

Fig.~\ref{fig:overall-performance} summarizes performance across the five metrics on 20 datasets and three detectors. NACRE matches NN-CE and NICE at 1.00 overall Validity and achieves the best overall scores on the four quality metrics. Among these three methods, NACRE has the lowest reconstruction error and the highest cross-detector Normality on held-out observations. The paired tests identify 32 significant improvements in favor of NACRE across the 40 baseline--metric comparisons after Holm correction.~\ref{app:statistics} provides the full test results.

The following subsections detail the results, starting with Validity and fit-based metrics in Sec.~\ref{sec:validity} and then turning to held-out evaluation in Sec.~\ref{sec:held-out}. Sec.~\ref{sec:interpretation} examines feature-level interpretations, while Sec.~\ref{sec:component analysis} and Sec.~\ref{sec:scale} analyze the contributions of NACRE's components and its sensitivity to neighborhood size and local dimension, respectively.

\subsection{Validity and fit-based evaluation}\label{sec:validity}
\begin{figure}[t]
    \centering
    \includegraphics[width=\linewidth]{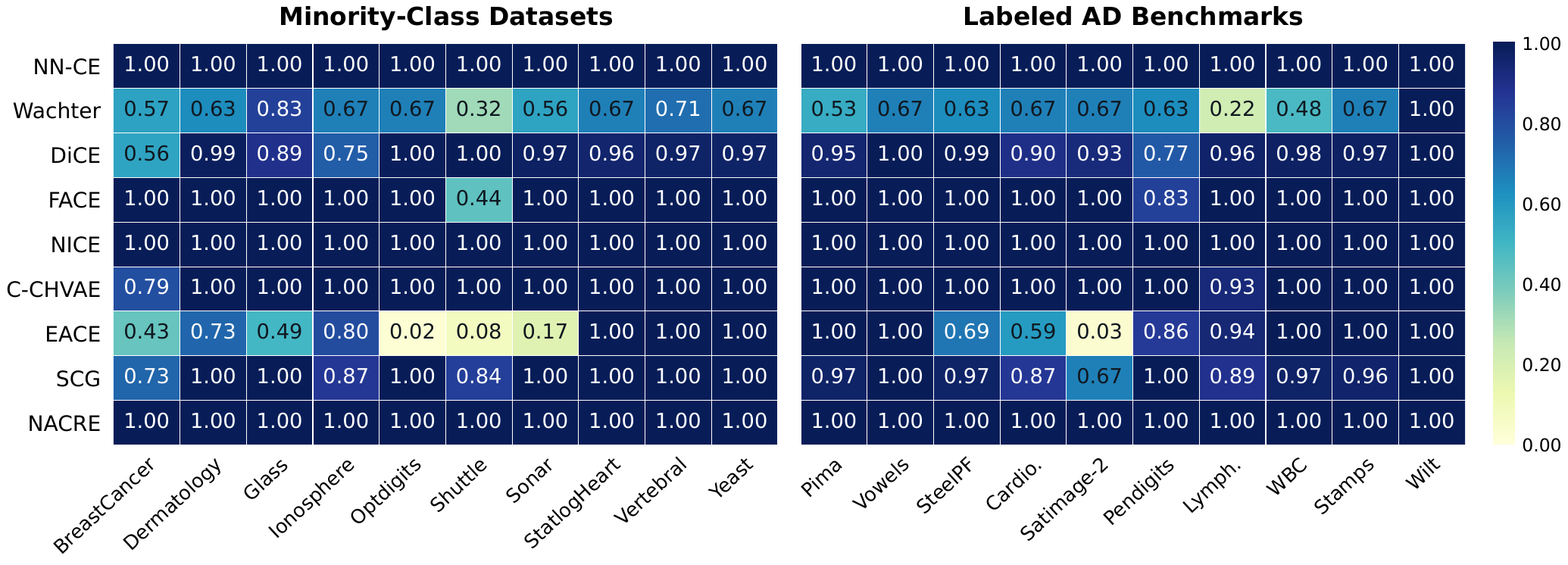}
    \caption{Counterfactual validity across 20 datasets, three anomaly detectors, and nine methods. The panels show the ten UCI minority-class datasets and the ten labeled ADBench datasets. Each cell reports the mean proportion of requested counterfactuals accepted by the explained detector for the corresponding method and dataset. Higher values indicate better performance.}
    \label{fig:validity}
\end{figure}

\textbf{Validity.} Fig.~\ref{fig:validity} presents the validity results for the two dataset groups. NACRE, NN-CE, and NICE achieve a validity of 1.00 on all 20 datasets. C-CHVAE, FACE, SCG, and DiCE achieve overall scores of 0.99, 0.96, 0.94, and 0.93, respectively. FACE shows a pronounced drop on Shuttle (0.44) and a smaller drop on Pendigits (0.83). EACE and Wachter obtain lower overall scores of 0.69 and 0.62, respectively. EACE achieves only 0.02 on Optdigits and 0.03 on Satimage-2 despite returning all five requested candidates for every query and run on both datasets. Its soft validity penalty allows the search to return candidates that the explained detector still classifies as anomalous.

NN-CE achieves full validity by retrieving training observations already accepted by the explained detector, while NICE uses such observations to guide feature edits. The following quality metrics examine how closely these outputs and those generated by NACRE align with normal data.

\begin{table*}[p]
\centering
\footnotesize
\setlength{\tabcolsep}{3pt}
\renewcommand{\arraystretch}{1.02}
\caption{Density across 20 datasets and three detectors. Dataset rows report mean $\pm$ sample SD across anomaly--detector queries after averaging accepted counterfactuals within runs and defined scores across runs. The Overall row reports mean $\pm$ sample SD across the 20 dataset means. The lowest mean in each row is bolded using unrounded values.}
\label{tab:density-twenty-datasets}
\resizebox{\linewidth}{!}{%
\begin{tabular}{@{}cl*{9}{c}@{}}
\toprule
 & Dataset & NN-CE & Wachter & DiCE & FACE & NICE & C-CHVAE & EACE & SCG & \textbf{NACRE} \\
\midrule
\multirow{10}{*}{\rotatebox[origin=c]{90}{\scriptsize\bfseries Minority-Class Datasets}} & BreastCancer & $1.31 \pm 0.06$ & $1.44 \pm 0.06$ & $1.38 \pm 0.09$ & $1.21 \pm 0.05$ & $1.44 \pm 0.15$ & $1.22 \pm 0.10$ & $1.52 \pm 0.08$ & $1.40 \pm 0.05$ & $\mathbf{0.97 \pm 0.02}$ \\
 & Dermatology & $1.27 \pm 0.19$ & $2.19 \pm 0.82$ & $1.10 \pm 0.08$ & $1.26 \pm 0.18$ & $1.43 \pm 0.42$ & $1.01 \pm 0.02$ & $1.21 \pm 0.03$ & $1.93 \pm 1.29$ & $\mathbf{0.94 \pm 0.00}$ \\
 & Glass & $1.06 \pm 0.11$ & $2.27 \pm 0.87$ & $1.98 \pm 1.62$ & $1.05 \pm 0.12$ & $2.05 \pm 0.81$ & $1.44 \pm 0.06$ & $1.53 \pm 0.19$ & $2.05 \pm 0.83$ & $\mathbf{0.94 \pm 0.00}$ \\
 & Ionosphere & $1.30 \pm 0.19$ & $1.86 \pm 0.59$ & $1.51 \pm 0.34$ & $1.24 \pm 0.14$ & $1.81 \pm 0.59$ & $1.14 \pm 0.11$ & $1.40 \pm 0.08$ & $1.74 \pm 0.48$ & $\mathbf{0.98 \pm 0.02}$ \\
 & Optdigits & $1.04 \pm 0.02$ & $1.50 \pm 0.20$ & $1.12 \pm 0.05$ & $1.04 \pm 0.02$ & $1.40 \pm 0.15$ & $1.08 \pm 0.02$ & $1.77 \pm 0.04$ & $1.42 \pm 0.13$ & $\mathbf{0.94 \pm 0.00}$ \\
 & Shuttle & $2.59 \pm 1.83$ & $1.73 \pm 0.62$ & $2.01 \pm 1.36$ & $3.68 \pm 2.26$ & $4.62 \pm 7.46$ & $6.83 \pm 4.82$ & $7.51 \pm 7.27$ & $5.72 \pm 6.31$ & $\mathbf{1.27 \pm 0.33}$ \\
 & Sonar & $1.11 \pm 0.06$ & $1.24 \pm 0.17$ & $1.09 \pm 0.05$ & $1.11 \pm 0.06$ & $1.25 \pm 0.14$ & $1.03 \pm 0.03$ & $1.29 \pm 0.09$ & $1.19 \pm 0.13$ & $\mathbf{0.95 \pm 0.00}$ \\
 & StatlogHeart & $1.20 \pm 0.03$ & $1.30 \pm 0.07$ & $1.17 \pm 0.05$ & $1.18 \pm 0.05$ & $1.23 \pm 0.14$ & $0.95 \pm 0.00$ & $1.01 \pm 0.01$ & $1.30 \pm 0.09$ & $\mathbf{0.91 \pm 0.00}$ \\
 & Vertebral & $1.14 \pm 0.03$ & $1.32 \pm 0.11$ & $1.20 \pm 0.06$ & $1.13 \pm 0.04$ & $1.30 \pm 0.11$ & $0.97 \pm 0.01$ & $0.99 \pm 0.01$ & $1.36 \pm 0.11$ & $\mathbf{0.91 \pm 0.00}$ \\
 & Yeast & $1.82 \pm 1.11$ & $2.74 \pm 1.00$ & $1.11 \pm 0.08$ & $1.82 \pm 1.12$ & $2.13 \pm 1.44$ & $1.55 \pm 0.08$ & $1.09 \pm 0.02$ & $2.89 \pm 1.21$ & $\mathbf{0.93 \pm 0.00}$ \\
\midrule
\multirow{10}{*}{\rotatebox[origin=c]{90}{\scriptsize\bfseries Labeled AD Benchmarks}} & Pima & $1.23 \pm 0.09$ & $1.47 \pm 0.14$ & $1.22 \pm 0.13$ & $1.19 \pm 0.10$ & $1.36 \pm 0.26$ & $1.07 \pm 0.03$ & $1.00 \pm 0.01$ & $1.45 \pm 0.26$ & $\mathbf{0.93 \pm 0.01}$ \\
 & Vowels & $1.12 \pm 0.09$ & $1.46 \pm 0.19$ & $1.14 \pm 0.11$ & $1.14 \pm 0.12$ & $1.35 \pm 0.25$ & $1.01 \pm 0.03$ & $1.03 \pm 0.01$ & $1.43 \pm 0.27$ & $\mathbf{0.94 \pm 0.00}$ \\
 & SteelPF & $1.25 \pm 0.20$ & $2.57 \pm 1.41$ & $1.69 \pm 1.03$ & $1.23 \pm 0.19$ & $1.60 \pm 0.39$ & $1.67 \pm 0.36$ & $1.45 \pm 0.06$ & $1.84 \pm 0.58$ & $\mathbf{0.93 \pm 0.01}$ \\
 & Cardio. & $1.07 \pm 0.05$ & $1.42 \pm 0.24$ & $1.20 \pm 0.09$ & $1.05 \pm 0.03$ & $1.24 \pm 0.17$ & $1.25 \pm 0.09$ & $1.40 \pm 0.08$ & $1.28 \pm 0.25$ & $\mathbf{0.94 \pm 0.01}$ \\
 & Satimage-2 & $1.03 \pm 0.04$ & $1.20 \pm 0.21$ & $1.15 \pm 0.18$ & $1.07 \pm 0.07$ & $1.22 \pm 0.18$ & $1.37 \pm 0.07$ & $2.32 \pm 0.19$ & $1.25 \pm 0.20$ & $\mathbf{0.96 \pm 0.00}$ \\
 & Pendigits & $1.13 \pm 0.09$ & $1.88 \pm 0.64$ & $1.37 \pm 0.57$ & $1.06 \pm 0.06$ & $1.43 \pm 0.39$ & $1.72 \pm 0.45$ & $1.28 \pm 0.05$ & $1.31 \pm 0.25$ & $\mathbf{0.94 \pm 0.00}$ \\
 & Lymph. & $1.41 \pm 0.36$ & $1.74 \pm 0.28$ & $1.07 \pm 0.08$ & $1.40 \pm 0.36$ & $1.61 \pm 0.72$ & $1.12 \pm 0.18$ & $1.09 \pm 0.03$ & $2.72 \pm 2.55$ & $\mathbf{0.96 \pm 0.02}$ \\
 & WBC & $1.54 \pm 0.21$ & $1.33 \pm 0.19$ & $1.52 \pm 0.09$ & $1.50 \pm 0.22$ & $1.38 \pm 0.20$ & $1.34 \pm 0.08$ & $1.07 \pm 0.02$ & $1.43 \pm 0.35$ & $\mathbf{0.94 \pm 0.01}$ \\
 & Stamps & $1.30 \pm 0.18$ & $1.69 \pm 0.26$ & $1.25 \pm 0.16$ & $1.23 \pm 0.18$ & $1.58 \pm 0.37$ & $1.09 \pm 0.08$ & $1.05 \pm 0.02$ & $1.71 \pm 0.30$ & $\mathbf{0.94 \pm 0.01}$ \\
 & Wilt & $1.11 \pm 0.05$ & $1.30 \pm 0.08$ & $1.12 \pm 0.10$ & $1.11 \pm 0.06$ & $1.17 \pm 0.12$ & $1.05 \pm 0.10$ & $1.02 \pm 0.01$ & $1.35 \pm 0.12$ & $\mathbf{0.93 \pm 0.00}$ \\
\midrule
 & Overall & $1.30 \pm 0.36$ & $1.68 \pm 0.45$ & $1.32 \pm 0.28$ & $1.33 \pm 0.58$ & $1.63 \pm 0.75$ & $1.50 \pm 1.28$ & $1.60 \pm 1.43$ & $1.84 \pm 1.03$ & $\mathbf{0.96 \pm 0.08}$ \\
\bottomrule
\end{tabular}%
}
\end{table*}

\textbf{Density.} Tab.~\ref{tab:density-twenty-datasets} shows that NACRE achieves the lowest mean Density on all 20 datasets, with an overall score of 0.96. NACRE reconstructs each proposal through a chart fitted to normal observations and favors candidates with lower LOF scores that lie close to observed normal neighbors. The chart shapes the feature combinations that enter the search, and the objective favors candidates with stronger local support. On Shuttle, NACRE and C-CHVAE both achieve full Validity, yet their Density scores differ substantially (1.27 versus 6.83). C-CHVAE ranks detector-accepted candidates by their distance from the query in latent space. This ranking can favor decoded candidates that are close to the query in the learned representation but have weak local density support in the standardized feature space.

\begin{table*}[p]
\centering
\footnotesize
\setlength{\tabcolsep}{3pt}
\renewcommand{\arraystretch}{1.02}
\caption{Distance across 20 datasets and three detectors. Dataset rows report mean $\pm$ sample SD across anomaly--detector queries after averaging accepted counterfactuals within runs and defined scores across runs. The Overall row reports mean $\pm$ sample SD across the 20 dataset means. The lowest mean in each row is bolded using unrounded values.}
\label{tab:distance-twenty-datasets}
\resizebox{\linewidth}{!}{%
\begin{tabular}{@{}cl*{9}{c}@{}}
\toprule
 & Dataset & NN-CE & Wachter & DiCE & FACE & NICE & C-CHVAE & EACE & SCG & \textbf{NACRE} \\
\midrule
\multirow{10}{*}{\rotatebox[origin=c]{90}{\scriptsize\bfseries Minority-Class Datasets}} & BreastCancer & $7.84 \pm 0.31$ & $10.25 \pm 1.03$ & $6.59 \pm 1.13$ & $7.36 \pm 0.57$ & $9.13 \pm 1.21$ & $9.20 \pm 1.21$ & $6.50 \pm 0.41$ & $9.26 \pm 0.46$ & $\mathbf{4.66 \pm 1.05}$ \\
 & Dermatology & $5.52 \pm 1.07$ & $8.48 \pm 3.22$ & $5.29 \pm 0.22$ & $5.40 \pm 1.00$ & $7.61 \pm 2.98$ & $4.52 \pm 0.41$ & $4.76 \pm 0.40$ & $11.78 \pm 8.91$ & $\mathbf{4.47 \pm 0.07}$ \\
 & Glass & $\mathbf{2.34 \pm 0.83}$ & $2.98 \pm 0.68$ & $3.59 \pm 1.13$ & $2.59 \pm 0.85$ & $4.10 \pm 1.65$ & $2.41 \pm 0.60$ & $4.40 \pm 0.78$ & $4.31 \pm 1.80$ & $3.33 \pm 1.20$ \\
 & Ionosphere & $4.96 \pm 1.14$ & $5.08 \pm 0.92$ & $5.80 \pm 1.68$ & $4.69 \pm 1.09$ & $7.38 \pm 2.29$ & $3.76 \pm 1.67$ & $4.58 \pm 0.30$ & $6.10 \pm 1.65$ & $\mathbf{2.85 \pm 0.75}$ \\
 & Optdigits & $5.29 \pm 0.32$ & $7.33 \pm 0.98$ & $5.60 \pm 0.65$ & $5.28 \pm 0.33$ & $7.08 \pm 0.65$ & $3.91 \pm 0.39$ & $8.21 \pm 0.54$ & $7.20 \pm 0.54$ & $\mathbf{3.69 \pm 0.97}$ \\
 & Shuttle & $3.55 \pm 1.33$ & $4.85 \pm 0.78$ & $3.82 \pm 1.42$ & $4.23 \pm 1.77$ & $4.93 \pm 6.38$ & $3.94 \pm 0.61$ & $4.37 \pm 2.34$ & $7.13 \pm 7.54$ & $\mathbf{3.24 \pm 0.80}$ \\
 & Sonar & $7.47 \pm 1.12$ & $8.27 \pm 0.73$ & $6.49 \pm 0.67$ & $7.43 \pm 1.06$ & $8.94 \pm 1.77$ & $\mathbf{2.53 \pm 1.01}$ & $9.07 \pm 1.46$ & $8.91 \pm 1.43$ & $3.43 \pm 0.29$ \\
 & StatlogHeart & $4.26 \pm 0.32$ & $5.06 \pm 0.55$ & $3.98 \pm 0.38$ & $4.09 \pm 0.49$ & $4.83 \pm 0.73$ & $\mathbf{0.16 \pm 0.03}$ & $1.56 \pm 0.08$ & $5.18 \pm 0.62$ & $1.13 \pm 0.02$ \\
 & Vertebral & $1.84 \pm 0.25$ & $2.28 \pm 0.20$ & $2.01 \pm 0.21$ & $1.81 \pm 0.24$ & $2.18 \pm 0.32$ & $\mathbf{0.79 \pm 0.11}$ & $1.84 \pm 0.46$ & $2.34 \pm 0.31$ & $0.84 \pm 0.72$ \\
 & Yeast & $4.67 \pm 4.05$ & $7.07 \pm 5.15$ & $1.91 \pm 0.36$ & $4.63 \pm 4.08$ & $5.56 \pm 4.84$ & $2.30 \pm 0.02$ & $2.02 \pm 0.23$ & $6.73 \pm 4.21$ & $\mathbf{1.84 \pm 0.09}$ \\
\midrule
\multirow{10}{*}{\rotatebox[origin=c]{90}{\scriptsize\bfseries Labeled AD Benchmarks}} & Pima & $3.78 \pm 0.58$ & $4.83 \pm 0.85$ & $3.25 \pm 0.81$ & $3.42 \pm 0.80$ & $4.34 \pm 1.40$ & $2.26 \pm 0.60$ & $\mathbf{0.90 \pm 0.06}$ & $5.11 \pm 1.25$ & $1.45 \pm 0.10$ \\
 & Vowels & $3.21 \pm 0.63$ & $3.27 \pm 0.49$ & $3.22 \pm 0.56$ & $3.17 \pm 0.61$ & $3.64 \pm 0.63$ & $2.30 \pm 0.71$ & $\mathbf{0.99 \pm 0.20}$ & $3.74 \pm 0.72$ & $2.97 \pm 0.34$ \\
 & SteelPF & $5.74 \pm 1.43$ & $6.38 \pm 2.00$ & $5.89 \pm 1.61$ & $6.05 \pm 1.62$ & $5.42 \pm 1.12$ & $\mathbf{3.46 \pm 1.48}$ & $3.66 \pm 0.33$ & $6.37 \pm 1.93$ & $5.03 \pm 0.90$ \\
 & Cardio. & $6.69 \pm 0.94$ & $7.67 \pm 1.46$ & $6.25 \pm 0.69$ & $6.58 \pm 1.01$ & $7.46 \pm 0.83$ & $5.80 \pm 0.60$ & $5.20 \pm 0.43$ & $7.96 \pm 1.37$ & $\mathbf{3.70 \pm 0.94}$ \\
 & Satimage-2 & $6.46 \pm 0.40$ & $8.11 \pm 1.53$ & $7.10 \pm 0.63$ & $\mathbf{6.40 \pm 0.65}$ & $7.51 \pm 0.89$ & $7.15 \pm 1.26$ & $7.29 \pm 0.66$ & $7.96 \pm 1.40$ & $7.06 \pm 0.95$ \\
 & Pendigits & $5.12 \pm 0.83$ & $4.94 \pm 0.98$ & $5.34 \pm 0.89$ & $5.01 \pm 0.93$ & $5.01 \pm 0.72$ & $5.04 \pm 0.58$ & $\mathbf{3.12 \pm 0.29}$ & $5.23 \pm 0.95$ & $4.10 \pm 0.46$ \\
 & Lymph. & $5.48 \pm 1.64$ & $6.66 \pm 0.67$ & $3.81 \pm 0.48$ & $5.41 \pm 1.68$ & $6.56 \pm 3.03$ & $2.34 \pm 1.62$ & $3.13 \pm 0.16$ & $11.30 \pm 10.40$ & $\mathbf{2.09 \pm 1.10}$ \\
 & WBC & $6.28 \pm 1.66$ & $8.91 \pm 1.52$ & $5.74 \pm 1.62$ & $6.11 \pm 1.95$ & $7.57 \pm 1.84$ & $4.92 \pm 1.07$ & $\mathbf{0.76 \pm 0.09}$ & $8.28 \pm 1.68$ & $1.05 \pm 0.16$ \\
 & Stamps & $3.28 \pm 0.86$ & $4.33 \pm 0.78$ & $2.94 \pm 0.79$ & $2.97 \pm 0.96$ & $4.20 \pm 1.80$ & $2.77 \pm 0.92$ & $\mathbf{1.30 \pm 0.19}$ & $4.64 \pm 1.63$ & $1.34 \pm 0.39$ \\
 & Wilt & $1.97 \pm 0.75$ & $2.12 \pm 0.90$ & $1.97 \pm 0.75$ & $1.88 \pm 0.70$ & $2.07 \pm 0.85$ & $1.69 \pm 0.76$ & $\mathbf{0.75 \pm 0.14}$ & $2.14 \pm 0.90$ & $1.50 \pm 0.34$ \\
\midrule
 & Overall & $4.79 \pm 1.74$ & $5.94 \pm 2.32$ & $4.53 \pm 1.67$ & $4.72 \pm 1.69$ & $5.78 \pm 2.04$ & $3.56 \pm 2.14$ & $3.72 \pm 2.56$ & $6.58 \pm 2.62$ & $\mathbf{2.99 \pm 1.61}$ \\
\bottomrule
\end{tabular}%
}
\end{table*}

\textbf{Distance.} Tab.~\ref{tab:distance-twenty-datasets} shows that NACRE achieves the lowest overall Distance (2.99), followed by C-CHVAE (3.56), and ranks first on eight of the 20 datasets. NACRE's neighborhood penalty draws candidates toward nearby fit-normal observations. This can also reduce Distance when the local neighborhood lies near the reference centroid. On Pima, EACE achieves lower Distance (0.90 versus 1.45), while NACRE achieves lower Density (0.93 versus 1.00), with both methods attaining full Validity. Pima uses a single centroid computed over all fit-normal observations, so Distance rewards closeness to that global reference. Density instead depends on the neighborhood around each candidate, which explains why the two metrics can favor different methods.

\subsection{Held-out evaluation results}\label{sec:held-out}

\begin{table*}[t]
\centering
\footnotesize
\setlength{\tabcolsep}{3pt}
\renewcommand{\arraystretch}{1.02}
\caption{RMS reconstruction error across 20 datasets and three detectors. Dataset rows report mean $\pm$ sample SD across anomaly--detector queries after averaging accepted counterfactuals within runs and defined scores across runs. The Overall row reports mean $\pm$ sample SD across the 20 dataset means. The lowest mean in each row is bolded using unrounded values.}
\label{tab:rms-twenty-datasets}
\resizebox{\linewidth}{!}{%
\begin{tabular}{@{}cl*{9}{c}@{}}
\toprule
 & Dataset & NN-CE & Wachter & DiCE & FACE & NICE & C-CHVAE & EACE & SCG & \textbf{NACRE} \\
\midrule
\multirow{10}{*}{\rotatebox[origin=c]{90}{\scriptsize\bfseries Minority-Class Datasets}} & BreastCancer & $0.82 \pm 0.08$ & $1.25 \pm 0.17$ & $0.83 \pm 0.15$ & $0.67 \pm 0.15$ & $1.05 \pm 0.25$ & $0.82 \pm 0.17$ & $0.96 \pm 0.07$ & $1.11 \pm 0.12$ & $\mathbf{0.23 \pm 0.08}$ \\
 & Dermatology & $0.49 \pm 0.04$ & $0.74 \pm 0.04$ & $0.54 \pm 0.07$ & $0.48 \pm 0.03$ & $0.78 \pm 0.27$ & $0.30 \pm 0.04$ & $0.75 \pm 0.03$ & $1.01 \pm 0.77$ & $\mathbf{0.17 \pm 0.00}$ \\
 & Glass & $0.32 \pm 0.09$ & $0.45 \pm 0.13$ & $0.60 \pm 0.34$ & $0.29 \pm 0.08$ & $0.82 \pm 0.68$ & $0.24 \pm 0.04$ & $0.77 \pm 0.10$ & $0.88 \pm 0.74$ & $\mathbf{0.09 \pm 0.01}$ \\
 & Ionosphere & $0.40 \pm 0.11$ & $0.51 \pm 0.11$ & $0.51 \pm 0.33$ & $0.36 \pm 0.12$ & $0.72 \pm 0.36$ & $0.18 \pm 0.07$ & $0.56 \pm 0.03$ & $0.64 \pm 0.28$ & $\mathbf{0.10 \pm 0.03}$ \\
 & Optdigits & $0.41 \pm 0.02$ & $0.68 \pm 0.08$ & $0.46 \pm 0.04$ & $0.41 \pm 0.02$ & $0.66 \pm 0.07$ & $0.27 \pm 0.02$ & $0.81 \pm 0.05$ & $0.67 \pm 0.06$ & $\mathbf{0.16 \pm 0.01}$ \\
 & Shuttle & $0.13 \pm 0.21$ & $0.51 \pm 0.10$ & $\mathbf{0.07 \pm 0.09}$ & $0.26 \pm 0.27$ & $0.17 \pm 0.21$ & $0.24 \pm 0.07$ & $0.42 \pm 0.19$ & $0.45 \pm 0.60$ & $0.10 \pm 0.08$ \\
 & Sonar & $0.67 \pm 0.10$ & $0.80 \pm 0.12$ & $0.69 \pm 0.12$ & $0.65 \pm 0.09$ & $0.90 \pm 0.21$ & $0.31 \pm 0.06$ & $1.00 \pm 0.14$ & $0.83 \pm 0.21$ & $\mathbf{0.28 \pm 0.03}$ \\
 & StatlogHeart & $0.89 \pm 0.08$ & $0.97 \pm 0.17$ & $0.84 \pm 0.09$ & $0.85 \pm 0.11$ & $0.96 \pm 0.27$ & $0.20 \pm 0.00$ & $0.37 \pm 0.02$ & $1.01 \pm 0.23$ & $\mathbf{0.16 \pm 0.01}$ \\
 & Vertebral & $0.21 \pm 0.07$ & $0.22 \pm 0.09$ & $0.23 \pm 0.05$ & $0.20 \pm 0.07$ & $0.27 \pm 0.19$ & $0.08 \pm 0.02$ & $0.21 \pm 0.02$ & $0.23 \pm 0.09$ & $\mathbf{0.03 \pm 0.00}$ \\
 & Yeast & $0.46 \pm 0.27$ & $0.82 \pm 0.14$ & $0.28 \pm 0.04$ & $0.46 \pm 0.28$ & $0.56 \pm 0.34$ & $0.30 \pm 0.01$ & $0.25 \pm 0.02$ & $0.91 \pm 0.42$ & $\mathbf{0.08 \pm 0.01}$ \\
\midrule
\multirow{10}{*}{\rotatebox[origin=c]{90}{\scriptsize\bfseries Labeled AD Benchmarks}} & Pima & $0.59 \pm 0.14$ & $0.90 \pm 0.33$ & $0.56 \pm 0.16$ & $0.47 \pm 0.10$ & $0.74 \pm 0.29$ & $0.49 \pm 0.13$ & $0.26 \pm 0.03$ & $0.88 \pm 0.37$ & $\mathbf{0.19 \pm 0.03}$ \\
 & Vowels & $0.34 \pm 0.06$ & $0.54 \pm 0.11$ & $0.35 \pm 0.06$ & $0.35 \pm 0.08$ & $0.55 \pm 0.15$ & $0.16 \pm 0.05$ & $0.25 \pm 0.02$ & $0.57 \pm 0.17$ & $\mathbf{0.10 \pm 0.02}$ \\
 & SteelPF & $0.19 \pm 0.14$ & $0.48 \pm 0.23$ & $0.24 \pm 0.16$ & $0.20 \pm 0.14$ & $0.58 \pm 0.18$ & $0.27 \pm 0.06$ & $0.60 \pm 0.04$ & $0.39 \pm 0.19$ & $\mathbf{0.03 \pm 0.02}$ \\
 & Cardio. & $0.55 \pm 0.13$ & $0.92 \pm 0.22$ & $0.62 \pm 0.08$ & $0.51 \pm 0.16$ & $0.72 \pm 0.16$ & $0.63 \pm 0.06$ & $0.74 \pm 0.04$ & $0.82 \pm 0.30$ & $\mathbf{0.12 \pm 0.03}$ \\
 & Satimage-2 & $0.30 \pm 0.03$ & $0.42 \pm 0.15$ & $0.29 \pm 0.07$ & $0.34 \pm 0.03$ & $0.33 \pm 0.12$ & $0.53 \pm 0.07$ & $0.98 \pm 0.09$ & $0.40 \pm 0.08$ & $\mathbf{0.10 \pm 0.01}$ \\
 & Pendigits & $0.29 \pm 0.10$ & $0.45 \pm 0.16$ & $0.38 \pm 0.18$ & $0.25 \pm 0.09$ & $0.43 \pm 0.18$ & $0.45 \pm 0.13$ & $0.44 \pm 0.03$ & $0.44 \pm 0.17$ & $\mathbf{0.08 \pm 0.03}$ \\
 & Lymph. & $1.06 \pm 0.34$ & $1.54 \pm 0.18$ & $0.76 \pm 0.13$ & $1.03 \pm 0.37$ & $1.47 \pm 0.75$ & $0.60 \pm 0.28$ & $0.73 \pm 0.05$ & $1.92 \pm 0.52$ & $\mathbf{0.38 \pm 0.08}$ \\
 & WBC & $1.19 \pm 0.37$ & $1.70 \pm 0.39$ & $1.12 \pm 0.31$ & $1.14 \pm 0.42$ & $1.28 \pm 0.58$ & $0.93 \pm 0.10$ & $0.24 \pm 0.03$ & $1.55 \pm 0.53$ & $\mathbf{0.16 \pm 0.06}$ \\
 & Stamps & $0.55 \pm 0.22$ & $0.57 \pm 0.41$ & $0.46 \pm 0.14$ & $0.44 \pm 0.21$ & $0.69 \pm 0.56$ & $0.41 \pm 0.12$ & $0.25 \pm 0.03$ & $0.77 \pm 0.61$ & $\mathbf{0.10 \pm 0.03}$ \\
 & Wilt & $0.08 \pm 0.03$ & $0.16 \pm 0.07$ & $0.09 \pm 0.04$ & $0.07 \pm 0.03$ & $0.09 \pm 0.05$ & $0.06 \pm 0.04$ & $0.06 \pm 0.01$ & $0.14 \pm 0.06$ & $\mathbf{0.02 \pm 0.01}$ \\
\midrule
 & Overall & $0.50 \pm 0.30$ & $0.73 \pm 0.40$ & $0.49 \pm 0.27$ & $0.47 \pm 0.28$ & $0.69 \pm 0.35$ & $0.37 \pm 0.23$ & $0.53 \pm 0.29$ & $0.78 \pm 0.43$ & $\mathbf{0.13 \pm 0.09}$ \\
\bottomrule
\end{tabular}%
}
\end{table*}

\textbf{Local reconstruction error.} Tab.~\ref{tab:rms-twenty-datasets} shows that NACRE achieves the lowest RMS on 19 of the 20 datasets and the lowest overall RMS (0.13), followed by C-CHVAE (0.37). NACRE reconstructs candidates through charts fitted to neighborhoods of normal training observations. Its lower error on held-out observations suggests that the feature relationships captured by these charts are also present in unseen normal data. NICE and SCG obtain higher overall RMS values of 0.69 and 0.78, respectively. Both use an accepted normal observation to guide edits to selected features, so the resulting candidates may retain query feature values that fit poorly with the edited ones in a held-out normal neighborhood.

\begin{figure}[t]
    \centering
    \includegraphics[width=\linewidth]{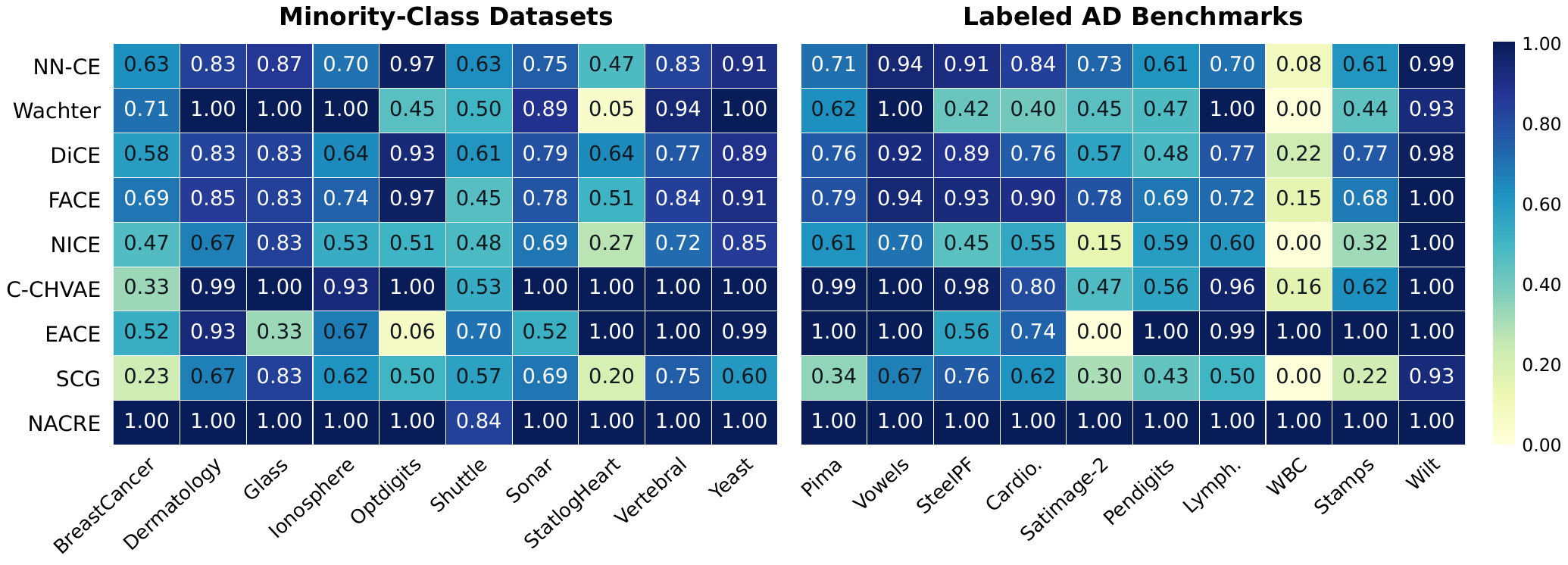}
    \caption{Counterfactual Normality across the ten UCI datasets and the ten labeled ADBench datasets. Each cell reports the mean proportion of valid counterfactuals also accepted by an independent detector trained on held-out normal observations. Higher values indicate greater cross-detector agreement.}
    \label{fig:normality}
\end{figure}

\textbf{Cross-detector normality.} Fig.~\ref{fig:normality} shows that NACRE achieves the highest overall Normality (0.99), followed by C-CHVAE (0.82). On WBC, NACRE and NN-CE both achieve full Validity, yet their Normality scores are 1.00 and 0.08, respectively. NN-CE selects nearby training observations that satisfy the explained detector. The WBC results show that these observations can still fall outside the acceptance region of a detector fitted to held-out normal data.

The two held-out metrics also capture different properties of the accepted counterfactuals. On Shuttle, DiCE achieves lower RMS than NACRE (0.07 versus 0.10), while NACRE achieves higher Normality (0.84 versus 0.61). Thus, closer agreement with the local principal directions of held-out normal observations can coexist with lower acceptance by the held-out detector.

\subsection{Feature importance comparison and counterfactual interpretation via a case study}
\label{sec:interpretation}
To examine how CEs extend the information provided by feature importance~\cite{zhou2025eace}, NACRE is compared with SHAP-guided perturbations on the ten UCI minority-class datasets using IForest. The comparison is followed by a case study of one Glass anomaly.

\paragraph{Comparison with SHAP-guided perturbations} SHAP values are estimated for the anomaly score using 64 fit-normal background observations and 256 forward/reverse permutation pairs per query. The SHAP-guided baseline modifies the three features with the largest absolute attributions. Continuous values are sampled uniformly within their fit-normal ranges, while features with at most three distinct observed values retain those levels. Up to five distinct, detector-accepted candidates closest to the query in standardized Euclidean distance are retained.

\begin{table}[t]
\centering
\small
\setlength{\tabcolsep}{2pt}
\caption{Comparison on the ten UCI minority-class datasets with IForest and seed 42. The NACRE and SHAP-guided Density rows report mean Density conditional on accepted outputs. The middle row reports SHAP-guided Validity. NACRE achieves a Validity of 1.00 on every dataset. N/A denotes cases without accepted counterfactuals. Bold marks the lowest defined Density.}
\label{tab:shap-perturbation}
\resizebox{\linewidth}{!}{%
\begin{tabular}{@{}l*{10}{c}@{}}
\toprule
Dataset & \shortstack{Breast\\Cancer} & Dermatology & Glass & Ionosphere & Optdigits & Shuttle & Sonar & \shortstack{Statlog\\Heart} & Vertebral & Yeast \\
\midrule
SHAP-guided Density & \text{N/A} & $2.57$ & $5.32$ & \text{N/A} & $1.62$ & $2.36$ & $1.24$ & $1.34$ & $1.38$ & $1.15$ \\
SHAP validity & $0.00$ & $1.00$ & $1.00$ & $0.00$ & $0.50$ & $1.00$ & $1.00$ & $0.90$ & $1.00$ & $1.00$ \\
NACRE Density & $\mathbf{0.96}$ & $\mathbf{0.94}$ & $\mathbf{0.94}$ & $\mathbf{0.99}$ & $\mathbf{0.94}$ & $\mathbf{1.62}$ & $\mathbf{0.94}$ & $\mathbf{0.91}$ & $\mathbf{0.91}$ & $\mathbf{0.93}$ \\
\bottomrule
\end{tabular}%
}
\end{table}

Tab.~\ref{tab:shap-perturbation} shows that NACRE achieves validity of 1.00 on every dataset. SHAP-guided perturbations find no accepted candidates on BreastCancer and Ionosphere, and achieve validity of 0.50 and 0.90 on Optdigits and StatlogHeart, respectively. Restricting changes to three highly attributed features therefore does not always reverse the detector's decision under this perturbation protocol. On the eight datasets where both methods have defined quality, NACRE achieves lower mean Density, indicating stronger local support under this metric. Density is conditional on accepted outputs, so comparisons with partial validity involve different query subsets. These findings evaluate the specified perturbation baseline rather than the correctness of SHAP attributions.

\paragraph{Glass case study} The analysis next examines the sole selected IForest query from Glass. Under the benchmark protocol, the minority tableware class is treated as anomalous relative to the remaining glass types. Tab.~\ref{tab:glass-case} reports the query, its SHAP values, and the first returned NACRE counterfactual in the original feature units.


\begin{table}[t]
\centering
\small
\setlength{\tabcolsep}{3pt}
\caption{Glass case study with original row 184, using IForest detector. SHAP explains the anomaly score: positive values raise it relative to the fit-normal background. The first returned NACRE CE is shown; $\Delta$ is CE minus query. RI is refractive index; other features are oxide weight percentages. RI uses five decimals, Fe three, and other attributes two.}
\label{tab:glass-case}
\resizebox{\linewidth}{!}{%
\begin{tabular}{@{}l*{9}{r}@{}}
\toprule
Feature & RI & Na & Mg & Al & Si & K & Ca & Ba & Fe \\
\midrule
SHAP & +0.0255 & +0.0487 & +0.0317 & +0.0257 & +0.0388 & +0.0147 & +0.0234 & -0.0039 & -0.0083 \\
Query & 1.51115 & 17.38 & 0.00 & 0.34 & 75.41 & 0.00 & 6.65 & 0.00 & 0.000 \\
NACRE CE & 1.51667 & 13.36 & 3.59 & 1.35 & 72.82 & 0.55 & 8.13 & 0.00 & 0.005 \\
$\Delta$ & +0.00552 & -4.02 & +3.59 & +1.01 & -2.59 & +0.55 & +1.48 & +0.00 & +0.005 \\
\bottomrule
\end{tabular}%
}
\end{table}

\begin{figure}[t]
    \centering
    \includegraphics[width=\linewidth]
        {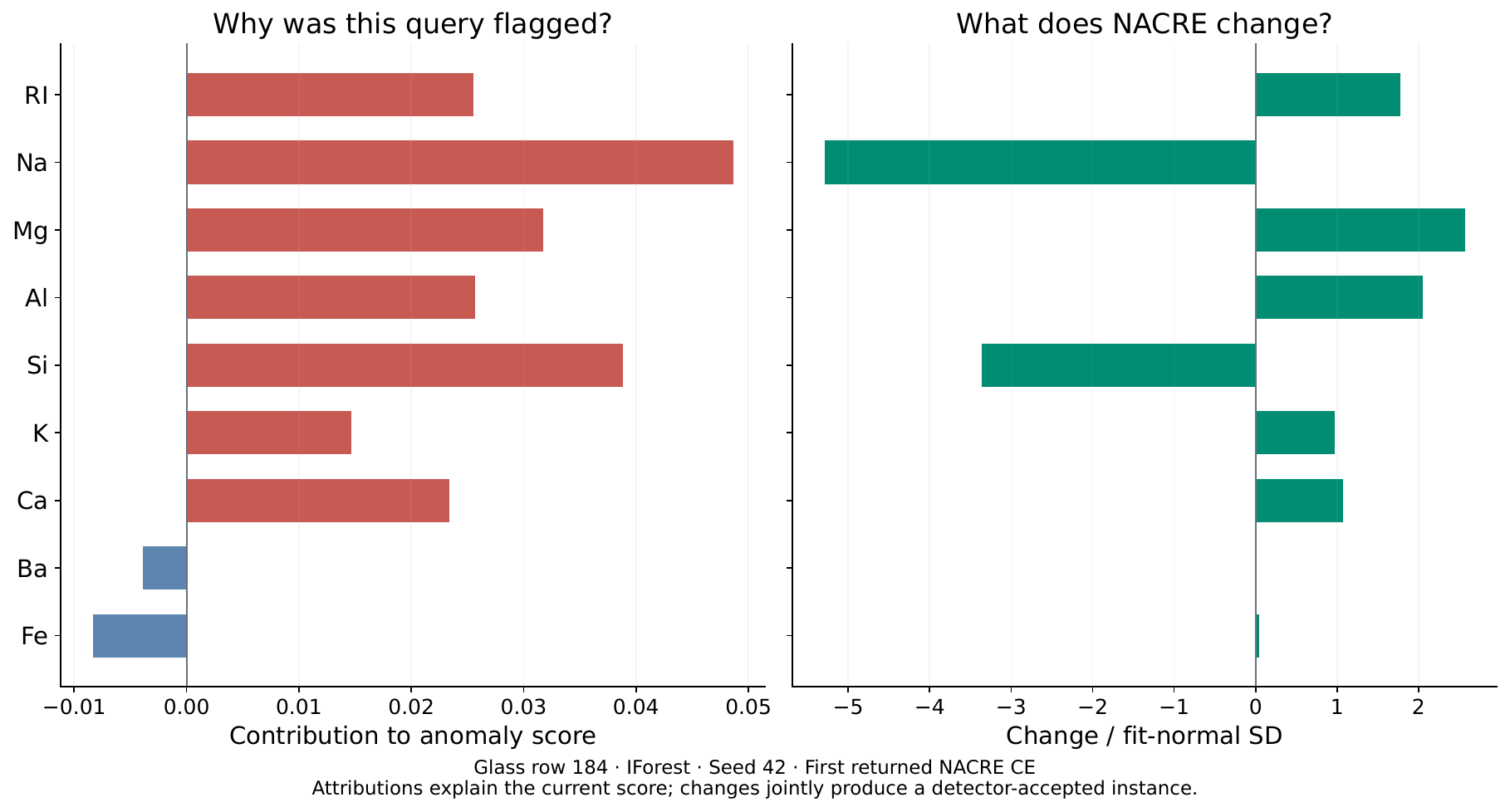}
    \caption{Feature attributions and counterfactual changes for a Glass anomaly. Left: SHAP contributions to the query's anomaly score, where positive values increase the score relative to the background expectation. Right: changes in the first NACRE counterfactual, divided by fit-normal feature standard deviations. The joint changes produce an instance accepted as normal by IForest.}
    \label{fig:glass-interpretation}
\end{figure}

Na, Si, and Mg have the largest absolute SHAP values for this instance. NACRE reduces Na from 17.38 to 13.36 and Si from 75.41 to 72.82, while increasing Mg from 0 to 3.59 and Al from 0.34 to 1.35. These values approach common fit-normal compositions, whose corresponding medians are 13.21, 72.80, 3.50, and 1.355. Ba remains numerically unchanged, and Fe changes only slightly.

Fig.~\ref{fig:glass-interpretation} connects attribution of the current prediction with the changes defining an alternative instance. Attribution magnitude and counterfactual change need not follow the same ordering: SHAP decomposes the current anomaly score, whereas NACRE constructs a joint feature profile accepted by the detector. The counterfactual thus supplies concrete directions and magnitudes of change alongside the attribution of the original alert.

\subsection{Component analysis}\label{sec:component analysis}

To examine the contributions of local reconstruction and neighborhood locality, NACRE is compared with four variants:

\begin{itemize}
    \item \textbf{Full-coordinate + KNN}: Removes chart-based reconstruction while retaining the original validity, proximity, density, and KNN objectives. This tests whether local reconstruction improves upon direct feature-space optimization.

    \item \textbf{Density + local residual}: Replaces chart-based reconstruction with a local PCA reconstruction penalty. This examines whether using local geometry as an optimization penalty is sufficient.

    \item \textbf{Charts without locality}: Removes the KNN objective while retaining the adaptive local charts, isolating the contribution of neighborhood locality.

    \item \textbf{Linear charts + locality}: Removes the quadratic reconstruction correction while preserving local charts and the KNN objective, examining the benefit of adaptive nonlinear reconstruction.
\end{itemize}

The complete NACRE method combines adaptive local reconstruction and neighborhood locality. The results are presented in Tab.~\ref{tab:ablation}.

\begin{table}[t]
\centering
\caption{Ablation and component analysis across 20 datasets and three anomaly detectors. Results are reported as mean $\pm$ standard deviation across anomaly--detector queries, after averaging counterfactuals and stochastic runs within each query. All variants achieve a validity of 1.00. The best mean value for each metric is highlighted in bold.}
\label{tab:ablation}
\resizebox{\textwidth}{!}{%
\begin{tabular}{lcccc}
\toprule
Variant & Density $\downarrow$ & Distance $\downarrow$
& RMS $\downarrow$ & Normality $\uparrow$ \\
\midrule
Full-coordinate + KNN
& $0.971 \pm 0.139$ & $3.179 \pm 1.517$
& $0.216 \pm 0.119$ & $0.975 \pm 0.088$ \\
Density + local residual
& $0.982 \pm 0.195$ & $3.823 \pm 3.948$
& $0.217 \pm 0.153$ & $0.962 \pm 0.155$ \\
Charts without locality
& $0.986 \pm 0.114$ & $3.539 \pm 2.047$
& $0.194 \pm 0.130$ & $0.945 \pm 0.206$ \\
Linear charts + locality
& $0.985 \pm 0.174$ & $3.001 \pm 1.481$
& $\mathbf{0.133 \pm 0.081}$ & $0.972 \pm 0.125$ \\
\midrule
NACRE
& $\mathbf{0.956 \pm 0.075}$ & $\mathbf{2.988 \pm 1.615}$
& $0.134 \pm 0.089$ & $\mathbf{0.992 \pm 0.037}$ \\
\bottomrule
\end{tabular}%
}
\end{table}
All variants achieve full Validity. Full-coordinate + KNN and Density + local residual obtain RMS values of 0.216 and 0.217, respectively, compared with 0.135 for NACRE. The local residual penalty scores candidates generated in the original feature space, while NACRE uses local charts to shape the feature combinations evaluated during search. The lower held-out RMS suggests that using local geometry during candidate generation improves agreement with unseen normal observations.

Removing the KNN objective increases Distance from 2.988 to 3.539 and RMS from 0.135 to 0.194, while Normality decreases from 0.992 to 0.945. Local charts capture how features vary together within normal neighborhoods, and the KNN term favors candidates close to observed normal points. The degradation after removing this term suggests that neighborhood locality adds useful guidance even when candidates are already reconstructed through local charts.

Linear charts + locality performs similarly to the complete method on Distance (3.001 versus 2.988) and achieves a marginally lower RMS (0.134 versus 0.135). The effect of the quadratic correction is more apparent in Density and Normality. With the correction, Density decreases from 0.985 to 0.956 and Normality increases from 0.972 to 0.992. These results suggest that linear charts capture most of the structure needed for low reconstruction error, with quadratic corrections offering additional gains in local density support and cross-detector agreement.

\subsection{Neighborhood scale and local dimension}\label{sec:scale}

\begin{figure*}[t]
    \centering
    \includegraphics[width=\linewidth]{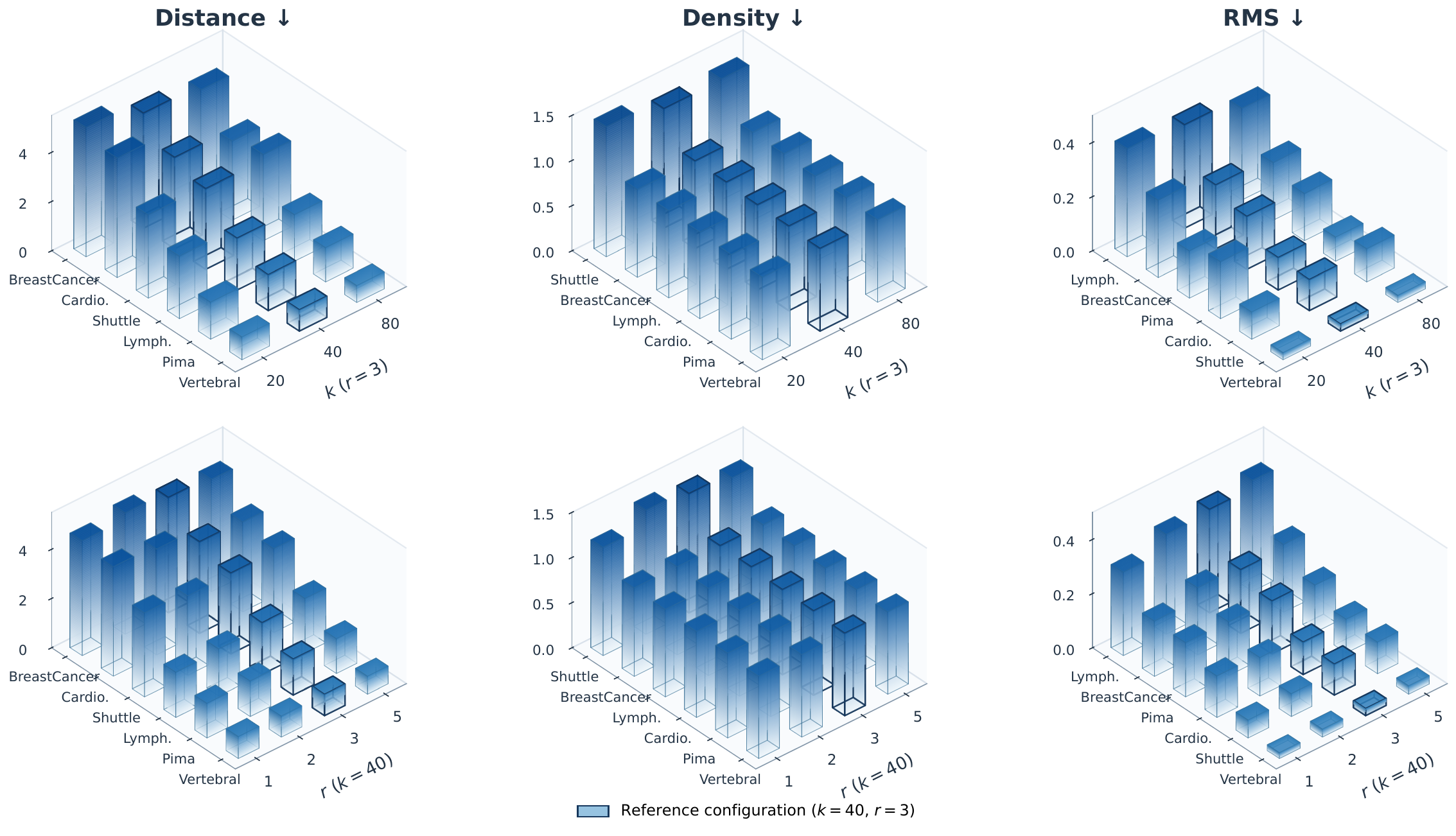}
    \caption{Sensitivity of NACRE to neighborhood size $k$ and local dimension $r$ on six datasets. The top row varies $k$ with $r=3$, and the bottom row varies $r$ with $k=40$. The three columns report mean Distance, Density, and RMS across three detectors and five optimizer seeds. Dark outlines mark the reference configuration $k=40,r=3$. Lower values indicate better performance.}
    \label{fig:sensitivity}
\end{figure*}

Fig.~\ref{fig:sensitivity} shows that the effect of neighborhood size depends on the dataset. Increasing $k$ from 20 to 80 reduces Distance on BreastCancer from 5.24 to 4.44 and RMS from 0.285 to 0.212. On Cardio., the same change reduces Distance from 4.83 to 3.21, Density from 0.954 to 0.937, and RMS from 0.210 to 0.089. On Shuttle, Distance and Density are lowest at $k=40$, and RMS increases as $k$ grows. Since $k$ controls both the observations used to fit each chart and the neighbors used in the KNN penalty, increasing it changes the local reconstruction and the criterion used to rank candidates. The Shuttle results show that the intermediate neighborhood size provides a better trade-off between the three metrics.

The local dimension $r$ controls how many principal directions each chart retains. Setting $r=1$ yields the lowest RMS on four of the six datasets, while Cardio. and Pima reach their lowest RMS at $r=3$ and $r=5$, respectively. On Lymph., increasing $r$ from 1 to 5 lowers Density from 0.966 to 0.958, while RMS rises from 0.308 to 0.408. This suggests that retaining more directions can improve local density support relative to fitting observations even when the generated candidates agree less closely with the local structure of held-out normals.

\section{Discussion}\label{sec:discussion}

NACRE incorporates normal-data geometry into counterfactual generation by reconstructing search proposals through bounded local charts. Unlike approaches that rely on density or reconstruction penalties to guide optimization, this mechanism allows locally observed feature relationships to shape the candidates being evaluated. The optimization objective then selects among these reconstructed candidates based on validity, proximity, density, and neighborhood consistency. As the reconstruction and search procedures operate without gradients or access to the detector's internal structure, the framework remains applicable to black-box anomaly detectors.

The experimental findings show the need to evaluate counterfactual quality beyond detector acceptance. NACRE, NN-CE, and NICE all achieve full validity on the 20 datasets. On held-out observations, NACRE achieves lower overall reconstruction error and higher cross-detector Normality than both baselines. These results are particularly informative because Density is already part of the optimization objective, whereas the held-out assessments use normal observations excluded from fitting. They provide additional evidence of agreement with the normal data structure, although they remain empirical measures rather than guarantees of distributional membership.

The component analysis clarifies the sources of these gains. Chart-based generation achieves better held-out reconstruction consistency than direct feature-space optimization or the use of a local reconstruction penalty. Neighborhood locality further improves performance, while quadratic corrections contribute relatively little beyond linear charts. The sensitivity experiments also show that the effects of neighborhood size and chart dimension vary across datasets. These findings suggest that the main advantage comes from combining geometric reconstruction with local neighborhood information, and that adapting chart parameters to the data may be more effective than simply increasing model complexity.

The framework has several limitations. Its local representations depend on the quality and coverage of the available normal observations. NACRE does not explicitly enforce immutable features, categorical constraints, or causal relationships, so the resulting explanations may not always correspond to feasible interventions. Future work could address these constraints and investigate adaptive local representations and computational scalability.

\section{Conclusion}\label{sec:conclusion}

This work introduced NACRE, a model-agnostic approach that uses local geometric reconstruction to guide counterfactual generation for anomaly detectors. Experiments on 20 datasets with three detectors demonstrate strong validity and favorable normal-data support, including evaluations on held-out observations. The results show that incorporating local structure directly into candidate generation is a promising alternative to relying on optimization penalties alone.


\section*{Declaration of competing interest}
The authors declare no competing financial interests or personal relationships that could have influenced this work.

\section*{Funding}
This research did not receive any specific grant from funding agencies in the public, commercial, or not-for-profit sectors.

\section*{Declaration of generative AI}
During the preparation of this manuscript, the authors used ChatGPT (OpenAI) and Gemini (Google) to improve language and clarity. All suggested content was reviewed and edited by the authors, who take full responsibility for the final manuscript.

\section*{Data and code availability}
The datasets used in this study are publicly available through the UCI Machine Learning Repository~\cite{uci_repository} and ADBench~\cite{han2022adbench}. The source code and experimental scripts will be made publicly available on GitHub upon acceptance of the manuscript.

\newpage
\bibliography{ref}
\bibliographystyle{elsarticle-num-names}

\newpage
\appendix
\section{Implementation details}\label{app:implementation}
\textbf{Local chart fitting.} NACRE uses $k=40$ normal neighbors, a maximum local dimension of $r=3$, and $m=8$ candidate anchors for reconstruction. Each chart is bounded by the 95th percentile of its neighbors' squared local-coordinate norms. Quadratic residual corrections are fitted using ridge regression with regularization coefficient $0.01$.

A BIC-type criterion selects between linear and quadratic reconstruction. Let $\mathrm{SSE}_1$ and $\mathrm{SSE}_2$ denote their residual sums of squares, $p=(r_i+1)(r_i+2)/2$, and $F_i=kd\max(10^{-4}\bar{\sigma}_i^2,10^{-8})$, where $\bar{\sigma}_i^2$ is the mean centered coordinate variance. The quadratic model is retained only if $\mathrm{SSE}_1>F_i$ and
\begin{equation}
\begin{aligned}
&k(d-r_i)\log\frac{\max(\mathrm{SSE}_2,F_i)}{\max(\mathrm{SSE}_1,F_i)}+p(d-r_i)\log k<0.
\end{aligned}
\end{equation}
Insufficient samples or numerical failures trigger a linear fallback.

\textbf{Objective calibration and search.} The objective weights for validity, proximity, density, and KNN are $(1,0.1,2,0.5)$, respectively. Normalization factors are estimated from 256 perturbed fit-normal observations, using Gaussian noise with standard deviation $0.5$ and seed 1729:
\begin{equation}
s_j=\max\left\{\operatorname{IQR}(L_j),
10^{-3}\operatorname{mean}|L_j|,10^{-8}\right\}.
\end{equation}
The validity term uses the detector-score spread for calibration.

The genetic algorithm uses a population of 100, initialized with the query, 49 perturbed observations, and 50 sampled fit-normal observations. Each of the 100 generations retains 10 elites and generates the remaining candidates through uniform crossover and Gaussian mutation (probability $0.2$, standard deviation $0.5$). Raw proposals are clipped to the fit-normal feature ranges. 

The Density + local residual variant retains the scale-normalized validity, proximity, and density terms with weights $1$, $0.1$, and $2$, respectively, and adds a scale-normalized local reconstruction penalty with weight $0.5$, defined as the mean squared orthogonal residual to a PCA model fitted to each candidate's $40$ nearest fit-normal observations, retaining up to three principal directions. All terms use the same fit-only calibration, and candidates are optimized directly in standardized feature space without chart decoding or additional KNN or boundary penalties.

\section{Baseline configurations}\label{app:baselines}

The following settings describe the implementations used in the experiments. To ensure a fair comparison, all hyperparameters follow the values recommended by the original authors, where possible.

\paragraph{NN-CE}
The method retrieves the nearest distinct fit-normal observations accepted by the explained detector, as described in Sec.~\ref{sec:experiment}. No optimization or additional candidate generation is performed.

\paragraph{Wachter~\cite{wachter2017counterfactual}}
Black-box finite-difference optimization is used with validity weight 50, learning rate $0.1$, perturbation $10^{-4}$, and 1,000 iterations. Candidate values are bounded by the fit-normal feature ranges.

\paragraph{DiCE~\cite{mothilal2020explaining}}
The genetic backend of \texttt{dice-ml} is used with 3,000 maximum iterations and five requested counterfactuals. Detector scores are mapped to pseudo-probabilities through a sigmoid function. Returned candidates are validated using the original detector.

\paragraph{FACE~\cite{poyiadzi2020face}}
A $k$NN graph is implemented with $k=20$, adaptive distance cutoff, and squared Euclidean edge costs. The Dijkstra search is limited to 500 visited nodes. Target nodes must satisfy the detector's fifth-percentile fit-normal score threshold. No nearest-neighbor fallback is applied.

\paragraph{EACE~\cite{zhou2025eace}}
The four-term objective is retained with label, proximity, density, and boundary weights of $(1,0.5,3,1)$, respectively. Following the authors' genetic search, ten perturbed copies of the query are initialized, with a target population of 50 and five elites. Multiplicative perturbations range from $0.8$ to $1.2$, without additional independent mutation or clipping. Search runs for at most 500 generations, with early-stopping tolerance $10^{-7}$ and patience 20. The first five members of the final population are returned without validity filtering and are subsequently evaluated using the original detector.

\paragraph{C-CHVAE~\cite{pawelczyk2020learning}}
The implementation uses a mixture VAE with five components, latent dimension $\min(6,d-1)$, and two hidden layers of 64 units. Training uses Adam with learning rate $0.001$ for 60 epochs. Counterfactual search samples 100 candidates per latent shell, with shell width $0.1$ and a maximum of 100 shells. The search stops when five valid counterfactuals are found, or the budget is exhausted.

\paragraph{NICE~\cite{brughmans2024nice}} The plausibility variant of NICE copies one feature value at a time from the nearest detector-accepted fit-normal observation, selected by range-normalized $\ell_1$ distance. Each edit maximizes the product of the gain in sigmoid-transformed detector score and the reduction in autoencoder reconstruction error. The autoencoder has two hidden layers of width $\max(16,\min(128,2d))$ and a bottleneck of width $\max(1,\min(32,\lfloor d/2\rfloor))$. It is trained per dataset and seed on fit-normal data scaled to $[-1,1]$ for 30 epochs using mean squared error and Adam (learning rate $0.001$, batch size 256). The first detector-accepted candidate is returned.

\paragraph{SCG~\cite{zhou2026detection}} The sparse counterfactual generation step of EAD-CE selects the nearest detector-accepted fit-normal observation by standardized Euclidean distance. Features are ranked by their absolute differences from the query. The top $\{1,2,3,5,10,\lfloor d/2\rfloor,d\}$ features are tested as subsets, excluding sizes above $d$, with eight bisection steps per subset. The valid candidate with the smallest $\ell_1$ change is retained. Search stops early upon finding a valid candidate with at most two selected features and an interpolation coefficient below $0.2$. If no valid candidate is found, ten bisection steps are used along the full query-to-reference direction.

\section{Detected anomaly queries}\label{app:queries}
Tab.~\ref{tab:detected-anomaly-queries} reports the number of labeled anomalies flagged by each explained detector and the number selected for counterfactual generation. Up to ten queries were selected per dataset--detector pair, yielding 236 anomaly--detector queries for the UCI datasets and 265 for the ADBench datasets.

\begin{table}[t]
\centering
\small
\caption{Detected anomalies and selected queries for the 20 datasets. Detected counts labeled anomalies flagged by the corresponding detector. Selected counts the flagged anomalies used as counterfactual queries, up to ten per dataset--detector pair.}
\label{tab:detected-anomaly-queries}
\resizebox{\linewidth}{!}{%
\begin{tabular}{@{}cl*{3}{rr}@{}}
\toprule
 & Dataset & \multicolumn{2}{c}{LOF} & \multicolumn{2}{c}{IForest} & \multicolumn{2}{c}{OCSVM} \\
\cmidrule(lr){3-4}\cmidrule(lr){5-6}\cmidrule(l){7-8}
 & & Detected & Selected & Detected & Selected & Detected & Selected \\
\midrule
\multirow{10}{*}{\rotatebox[origin=c]{90}{\scriptsize\bfseries Minority-Class Datasets}} & BreastCancer & 166 & 10 & 178 & 10 & 201 & 10 \\
 & Dermatology & 20 & 10 & 11 & 10 & 20 & 10 \\
 & Glass & 2 & 2 & 1 & 1 & 3 & 3 \\
 & Ionosphere & 98 & 10 & 82 & 10 & 122 & 10 \\
 & Optdigits & 545 & 10 & 91 & 10 & 34 & 10 \\
 & Shuttle & 10 & 10 & 5 & 5 & 10 & 10 \\
 & Sonar & 2 & 2 & 4 & 4 & 75 & 10 \\
 & StatlogHeart & 42 & 10 & 69 & 10 & 99 & 10 \\
 & Vertebral & 8 & 8 & 6 & 6 & 13 & 10 \\
 & Yeast & 5 & 5 & 5 & 5 & 5 & 5 \\
\midrule
\multirow{10}{*}{\rotatebox[origin=c]{90}{\scriptsize\bfseries Labeled AD Benchmarks}} & Pima & 32 & 10 & 49 & 10 & 94 & 10 \\
 & Vowels & 40 & 10 & 10 & 10 & 32 & 10 \\
 & SteelPF & 37 & 10 & 104 & 10 & 180 & 10 \\
 & Cardio. & 152 & 10 & 128 & 10 & 255 & 10 \\
 & Satimage-2 & 69 & 10 & 67 & 10 & 69 & 10 \\
 & Pendigits & 152 & 10 & 116 & 10 & 143 & 10 \\
 & Lymph. & 6 & 6 & 6 & 6 & 6 & 6 \\
 & WBC & 9 & 9 & 10 & 10 & 10 & 10 \\
 & Stamps & 8 & 8 & 6 & 6 & 28 & 10 \\
 & Wilt & 38 & 10 & 1 & 1 & 3 & 3 \\
\bottomrule
\end{tabular}%
}
\end{table}

\section{Statistical analysis}\label{app:statistics}
This section compares NACRE with eight baselines on five evaluation metrics across five optimizer seeds. For each seed, scores are first computed within each query and then averaged across common queries within each detector. The three detectors receive equal weight within each dataset, and the included datasets receive equal weight within each run. Each test uses five paired run-level differences. Stored outputs are reused as fixed comparators for deterministic baselines. For comparisons with Wachter, NICE, and SCG, only the first-ranked NACRE counterfactual is used per query and seed to match the baselines' single-output setting. Validity uses a denominator of one for both methods in these comparisons.

For the four quality metrics, a query is retained when both methods have defined scores in all five runs. A dataset is included when each of its three detectors retains at least one common query. The quality comparisons cover 14 datasets for EACE, 19 for SCG, and one for Wachter (Wilt), where 14 common anomaly--detector queries are retained. Validity comparisons cover all 20 datasets because unsuccessful generation yields a defined Validity of zero.

Differences are oriented so that positive values favor NACRE. For Density, Distance, and RMS, the NACRE score is subtracted from the baseline score. For Validity and Normality, the baseline score is subtracted from the NACRE score. One-sided paired $t$-tests assess $H_0:\mathbb{E}[\Delta]\leq 0$ against $H_1:\mathbb{E}[\Delta]>0$, where $\Delta$ is the oriented run-level difference. The tests assume independent, approximately normally distributed differences. Holm correction covers all 40 baseline--metric comparisons. The reported 95\% confidence intervals are two-sided and unadjusted.

The Validity differences against Wachter, FACE, and SCG and the Normality difference against Wachter are positive and constant across seeds. The corresponding tests are reported as N/A and enter the Holm correction with $p=1$. The all-zero Validity differences against NN-CE and NICE receive $p=1$ by convention.

\begin{table}[t]
\centering
\small
\renewcommand{\arraystretch}{.86}
\caption{Exploratory directional paired analysis on 10 original UCI datasets and 10 ADBench datasets selected by observed NACRE performance. Each seed supplies one macro-mean on a fixed common-query panel, weighting the three detectors equally within each dataset and included datasets equally within each run. One-sided paired $t$-tests on five run differences test for positive mean improvement, assuming independent and approximately normal differences. Improvement is baseline minus NACRE for Density, Distance and RMS, and NACRE minus baseline for Validity and Normality. Wachter, NICE, and SCG are compared with the first-ranked NACRE counterfactual per query and seed. In these comparisons, Validity uses a denominator of one for both methods. Deterministic baselines supply a fixed comparator. D/Q denotes included datasets and common anomaly--detector queries per run. Validity and Normality changes are in percentage points. The 95\% intervals are two-sided and unadjusted. Holm correction covers all 40 directional comparisons. Adjusted $p$-values below 0.05 are bold. N/A denotes no complete panel or an undefined test or interval for constant differences. All-zero differences receive $p=1$.}
\label{tab:seed-statistics-onesided-20datasets}
\resizebox{\textwidth}{!}{%
\begin{tabular}{llrcccc}
\toprule
Comparator & Metric & D/Q & Mean change $\pm$ run SD & 95\% CI & $p_{+}$ & $p_{+,\mathrm{Holm}}$ \\
\midrule
NN-CE & Density & 20/501 & $+0.371 \pm 0.003$ & $[+0.368, +0.375]$ & $3.22\times10^{-10}$ & $\mathbf{1.06\times10^{-8}}$ \\
NN-CE & Distance & 20/501 & $+1.823 \pm 0.029$ & $[+1.787, +1.858]$ & $7.23\times10^{-9}$ & $\mathbf{1.59\times10^{-7}}$ \\
NN-CE & Validity & 20/501 & $+0.000 \pm 0.000$ & N/A & $1.0000$ & $1.0000$ \\
NN-CE & RMS & 20/501 & $+0.368 \pm 0.003$ & $[+0.364, +0.372]$ & $6.19\times10^{-10}$ & $\mathbf{1.92\times10^{-8}}$ \\
NN-CE & Normality & 20/501 & $+27.857 \pm 0.208$ & $[+27.599, +28.115]$ & $3.70\times10^{-10}$ & $\mathbf{1.19\times10^{-8}}$ \\
\midrule
Wachter & Density & 1/14 & $+0.393 \pm 0.006$ & $[+0.386, +0.401]$ & $6.68\times10^{-9}$ & $\mathbf{1.54\times10^{-7}}$ \\
Wachter & Distance & 1/14 & $+1.084 \pm 0.212$ & $[+0.821, +1.347]$ & $0.0002$ & $\mathbf{0.0018}$ \\
Wachter & Validity & 20/501 & $+40.093 \pm 0.000$ & N/A & N/A & N/A \\
Wachter & RMS & 1/14 & $+0.100 \pm 0.008$ & $[+0.089, +0.110]$ & $5.35\times10^{-6}$ & $\mathbf{7.49\times10^{-5}}$ \\
Wachter & Normality & 1/14 & $+33.333 \pm 0.000$ & N/A & N/A & N/A \\
\midrule
DiCE & Density & 20/487 & $+0.414 \pm 0.015$ & $[+0.395, +0.432]$ & $2.00\times10^{-7}$ & $\mathbf{3.39\times10^{-6}}$ \\
DiCE & Distance & 20/487 & $+1.540 \pm 0.027$ & $[+1.506, +1.573]$ & $1.13\times10^{-8}$ & $\mathbf{2.27\times10^{-7}}$ \\
DiCE & Validity & 20/501 & $+7.339 \pm 0.463$ & $[+6.765, +7.914]$ & $1.89\times10^{-6}$ & $\mathbf{3.02\times10^{-5}}$ \\
DiCE & RMS & 20/487 & $+0.364 \pm 0.006$ & $[+0.356, +0.371]$ & $9.12\times10^{-9}$ & $\mathbf{1.92\times10^{-7}}$ \\
DiCE & Normality & 20/487 & $+27.280 \pm 0.588$ & $[+26.550, +28.011]$ & $2.59\times10^{-8}$ & $\mathbf{4.92\times10^{-7}}$ \\
\midrule
FACE & Density & 20/482 & $+0.348 \pm 0.002$ & $[+0.345, +0.350]$ & $8.43\times10^{-11}$ & $\mathbf{3.20\times10^{-9}}$ \\
FACE & Distance & 20/482 & $+1.665 \pm 0.024$ & $[+1.635, +1.694]$ & $5.26\times10^{-9}$ & $\mathbf{1.26\times10^{-7}}$ \\
FACE & Validity & 20/501 & $+3.167 \pm 0.000$ & N/A & N/A & N/A \\
FACE & RMS & 20/482 & $+0.337 \pm 0.003$ & $[+0.332, +0.341]$ & $1.13\times10^{-9}$ & $\mathbf{3.28\times10^{-8}}$ \\
FACE & Normality & 20/482 & $+25.891 \pm 0.183$ & $[+25.664, +26.117]$ & $2.97\times10^{-10}$ & $\mathbf{1.01\times10^{-8}}$ \\
\midrule
NICE & Density & 20/501 & $+0.760 \pm 0.024$ & $[+0.730, +0.790]$ & $1.23\times10^{-7}$ & $\mathbf{2.21\times10^{-6}}$ \\
NICE & Distance & 20/501 & $+2.901 \pm 0.025$ & $[+2.870, +2.931]$ & $6.42\times10^{-10}$ & $\mathbf{1.92\times10^{-8}}$ \\
NICE & Validity & 20/501 & $+0.000 \pm 0.000$ & N/A & $1.0000$ & $1.0000$ \\
NICE & RMS & 20/501 & $+0.572 \pm 0.003$ & $[+0.567, +0.576]$ & $1.42\times10^{-10}$ & $\mathbf{5.11\times10^{-9}}$ \\
NICE & Normality & 20/501 & $+46.075 \pm 0.608$ & $[+45.320, +46.830]$ & $3.64\times10^{-9}$ & $\mathbf{9.47\times10^{-8}}$ \\
\midrule
C-CHVAE & Density & 20/480 & $+0.569 \pm 0.112$ & $[+0.430, +0.708]$ & $0.0002$ & $\mathbf{0.0018}$ \\
C-CHVAE & Distance & 20/480 & $+0.587 \pm 0.187$ & $[+0.355, +0.820]$ & $0.0011$ & $\mathbf{0.0098}$ \\
C-CHVAE & Validity & 20/501 & $+1.367 \pm 1.262$ & $[-0.200, +2.933]$ & $0.0363$ & $0.2904$ \\
C-CHVAE & RMS & 20/480 & $+0.238 \pm 0.019$ & $[+0.215, +0.262]$ & $4.78\times10^{-6}$ & $\mathbf{7.16\times10^{-5}}$ \\
C-CHVAE & Normality & 20/480 & $+17.916 \pm 2.601$ & $[+14.686, +21.145]$ & $5.18\times10^{-5}$ & $\mathbf{0.0006}$ \\
\midrule
EACE & Density & 14/322 & $+0.212 \pm 0.003$ & $[+0.209, +0.216]$ & $3.09\times10^{-9}$ & $\mathbf{8.35\times10^{-8}}$ \\
EACE & Distance & 14/322 & $+0.009 \pm 0.039$ & $[-0.040, +0.058]$ & $0.3155$ & $1.0000$ \\
EACE & Validity & 20/501 & $+29.457 \pm 0.348$ & $[+29.025, +29.889]$ & $2.33\times10^{-9}$ & $\mathbf{6.53\times10^{-8}}$ \\
EACE & RMS & 14/322 & $+0.285 \pm 0.004$ & $[+0.280, +0.289]$ & $3.75\times10^{-9}$ & $\mathbf{9.47\times10^{-8}}$ \\
EACE & Normality & 14/322 & $+7.893 \pm 0.783$ & $[+6.921, +8.865]$ & $1.14\times10^{-5}$ & $\mathbf{0.0001}$ \\
\midrule
SCG & Density & 19/445 & $+0.861 \pm 0.003$ & $[+0.858, +0.865]$ & $9.74\times10^{-12}$ & $\mathbf{3.89\times10^{-10}}$ \\
SCG & Distance & 19/445 & $+3.858 \pm 0.026$ & $[+3.825, +3.891]$ & $2.63\times10^{-10}$ & $\mathbf{9.20\times10^{-9}}$ \\
SCG & Validity & 20/501 & $+6.222 \pm 0.000$ & N/A & N/A & N/A \\
SCG & RMS & 19/445 & $+0.678 \pm 0.003$ & $[+0.674, +0.681]$ & $3.89\times10^{-11}$ & $\mathbf{1.52\times10^{-9}}$ \\
SCG & Normality & 19/445 & $+47.972 \pm 0.270$ & $[+47.637, +48.307]$ & $1.20\times10^{-10}$ & $\mathbf{4.45\times10^{-9}}$ \\
\bottomrule
\end{tabular}%
}
\end{table}

Tab.~\ref{tab:seed-statistics-onesided-20datasets} reports 32 significant improvements in favor of NACRE after Holm correction. NACRE achieves significantly lower Density and RMS than all eight baselines on their respective common-query panels. Against Wachter, NACRE also achieves significantly lower Distance on the retained Wilt queries. For Distance, the improvement over C-CHVAE is significant ($p_{\mathrm{Holm}}=0.0098$), while the comparison with EACE does not reach significance ($p_{\mathrm{Holm}}=1.0000$). For Validity, the comparison with C-CHVAE does not reach significance ($p_{\mathrm{Holm}}=0.2904$).

These tests assess variation across optimizer seeds on the retained benchmark panels. With five runs, the normality assumption is difficult to assess. As a sensitivity check, the minimum attainable raw $p$-value for the directional exact sign-flip tests is $1/2^5=0.03125$. No comparison reaches significance after Holm correction under this check.

\end{document}